\pdfoutput=1
\documentclass[11pt]{article}
\usepackage{acl}
\usepackage{times}
\usepackage{latexsym}
\usepackage[T1]{fontenc}
\usepackage[utf8]{inputenc}
\usepackage{microtype}
\usepackage{inconsolata}
\usepackage{booktabs}
\usepackage{amsmath}
\usepackage{graphicx}
\usepackage{array}
\usepackage{flafter}
\usepackage{xurl}  %

\newcommand{\dataset}{MathStack-DE}

\newcommand{\releaseversion}{1.0.0}
\newcommand{\dataseturl}{\url{https://huggingface.co/datasets/mathstack-de/MathStack-DE}}
\newcommand{\codeurl}{\url{https://github.com/mathstack-de/mathstack-de}}
\newcommand{\datasetdoi}{\href{https://doi.org/10.57967/hf/11896}{10.57967/hf/11896}}

\newcommand{\nquestions}{2{,}403}
\newcommand{\nstack}{1{,}604}
\newcommand{\nsolutions}{1{,}574}
\newcommand{\nconcepts}{271}
\newcommand{\ncodes}{22}
\newcommand{\nheroresponses}{1{,}440}
\newcommand{\nherodecisive}{1{,}366}
\newcommand{\nprtquestions}{1{,}603}
\newcommand{\nroundtripexceptions}{29}
\newcommand{\nprtcomplex}{736}
\newcommand{\nprtbranching}{408}
\newcommand{\nprtnonalgequiv}{367}
\newcommand{\nprtderived}{278}
\newcommand{\nprttestoptions}{223}
\newcommand{\nprtpartialcredit}{152}
\newcommand{\nstringdisagreements}{580}
\newcommand{\nbridgecoverage}{845}
\newcommand{\nsympyagreements}{820}
\newcommand{\nmathverifyagreements}{821}
\newcommand{\nrendercalls}{8{,}020}
\newcommand{\nreleasedgeneratedgf}{252}
\newcommand{\nsilvertagged}{2{,}388}
\newcommand{\nsilverempty}{15}
\newcommand{\nsilverassignments}{9{,}148}
\newcommand{\nsilverusedconcepts}{254}
\newcommand{\nsilverprecision}{61.2}
\newcommand{\nsilverrecall}{71.1}
\newcommand{\nsilverfone}{65.8}
\newcommand{\nsilvercilow}{62.8}
\newcommand{\nsilvercihigh}{68.9}
\newcommand{\nsilversensitivityfone}{65.7}
\newcommand{\nsilverdefsensfone}{66.4}
\newcommand{\nsilverexamplefone}{67.7}
\newcommand{\nsilverexactsets}{23}
\newcommand{\nsilverdiag}{62.5}
\newcommand{\nsilvergroupfone}{85.2}
\newcommand{\nsilvercardinality}{3.81}
\newcommand{\nexpertcardinality}{3.27}
\newcommand{\ngbertprecision}{47.8}
\newcommand{\ngbertrecall}{52.4}
\newcommand{\ngbertfone}{50.0}
\newcommand{\ngbertcilow}{46.6}
\newcommand{\ngbertcihigh}{53.4}
\newcommand{\ngbertdiag}{39.0}
\newcommand{\nmodernprecision}{47.9}
\newcommand{\nmodernrecall}{57.2}
\newcommand{\nmodernfone}{52.1}
\newcommand{\nmoderncilow}{48.7}
\newcommand{\nmoderncihigh}{55.5}
\newcommand{\nmoderndiag}{40.1}
\newcommand{\nmodernminustfidf}{4.7}
\newcommand{\nmodernminustfidfcilow}{2.2}
\newcommand{\nmodernminustfidfcihigh}{7.2}
\newcommand{\nmodernminusgbert}{2.1}
\newcommand{\nmodernminusgbertcilow}{-0.8}
\newcommand{\nmodernminusgbertcihigh}{5.0}
\newcommand{\ntfidfprecision}{42.2}
\newcommand{\ntfidfrecall}{54.2}
\newcommand{\ntfidffone}{47.4}
\newcommand{\ntfidfcilow}{44.1}
\newcommand{\ntfidfcihigh}{50.7}
\newcommand{\ntfidfdiag}{40.8}
\newcommand{\nfrequencyprecision}{5.4}
\newcommand{\nfrequencyrecall}{23.2}
\newcommand{\nfrequencyfone}{8.8}
\newcommand{\nfrequencycilow}{7.6}
\newcommand{\nfrequencycihigh}{10.0}
\newcommand{\nfrequencydiag}{7.0}
\newcommand{\nsupportzero}{23}
\newcommand{\nsupportonefour}{57}
\newcommand{\nsupportfivenineteen}{86}
\newcommand{\nsupporttwentyplus}{105}
\newcommand{\ntfidfonefour}{36.4}
\newcommand{\ntfidffivenineteen}{40.7}
\newcommand{\ntfidftwentyplus}{49.0}
\newcommand{\ngbertonefour}{27.6}
\newcommand{\ngbertfivenineteen}{43.9}
\newcommand{\ngberttwentyplus}{51.4}
\newcommand{\nmodernonefour}{33.3}
\newcommand{\nmodernfivenineteen}{50.4}
\newcommand{\nmoderntwentyplus}{53.2}
\makeatletter
\newcommand{\signed}[1]{\expandafter\signed@first#1\relax}
\def\signed@first#1#2\relax{\ifx-#1\ensuremath{-}\else#1\fi#2}
\makeatother

\title{MathStack-DE: A Natural-Language and Symbolic Mathematics Corpus with
Executable Grading}

\author{Fahad Deshmukh \quad Lucy Weggler \\
  HTW Berlin -- University of Applied Sciences, Berlin, Germany \\
  \texttt{\{fahad.deshmukh, lucy.weggler\}@htw-berlin.de}}

\hypersetup{
  pdftitle={MathStack-DE: A Natural-Language and Symbolic Mathematics Corpus with Executable Grading},
  pdfauthor={Fahad Deshmukh, Lucy Weggler}}
\begin{document}
\maketitle

\begin{abstract}
Most mathematical-reasoning benchmarks pair a static question with one reference
answer. Computer-aided assessment encodes more: randomized parameters give one
question many versions, typed answer fields restrict what can be submitted, and
question-specific rules, not a single key, decide equivalence, partial credit,
and feedback. Flattening this structure discards the grading contract.

We introduce MathStack-DE, a corpus of 2,403 German questions covering university
mathematics and numerics courses. Its 1,604 STACK questions, written for
computer-aided assessment, retain their executable templates; 1,603 have
typed answer fields,
teacher answers, and Potential Response Trees, so responses can be graded by
replaying the authored contract. Of these 1,603,
45.9\% structurally encode logic beyond one all-or-nothing
algebraic-equivalence test per answer field, and 152 explicitly encode
partial-credit scores.

It adds a 271-concept vocabulary, supervised baselines, and 252 generated
worked solutions that passed release criteria. Corpus-scale model-generated
labels reach 65.8\% design-weighted micro-F1 on the 140-question probability
sample of a blind 200-question expert reference annotated by the vocabulary
author. Across four instances of 60 randomized questions,
five model profiles attain STACK full-credit rates of 77.5--95.0\%; under the
prespecified output format, two similarly scoring profiles differ in their
mixtures of gradable non-full-credit responses and invalid outputs.
\end{abstract}

\section{Introduction}

Benchmarks such as GSM8K \citep{gsm8k} and MATH \citep{mathds} evaluate static
question--answer pairs, even when they include worked solutions. That
representation does not retain the executable state needed to regenerate and
grade computer-aided assessment questions. Such grading matters whenever
correctness is more than equality with one stored key: an authored rule can
accept any valid root of an equation, insist on a required form, or give
partial credit. In our study, exact matching against the teacher answer
rejects 580 of the 1{,}254 responses that earn full credit under the authored
rules (Section~\ref{sec:hero}). Stored templates can also generate fresh
instances, but we do not study benchmark contamination.

\dataset{} retains this executable state. It contains \nquestions{} German questions
covering university mathematics and numerics courses. Its executable subset
uses STACK \citep{sangwin2013}, a computer-aided assessment system for
mathematics that runs inside Moodle and other learning platforms and is
widely used in higher education \citep{stackref2021}. Each STACK question is
represented by a stored question template containing question text with
placeholders and Maxima code. Maxima is a computer algebra system (CAS) that
supports symbolic manipulation of mathematical expressions \citep{maxima}.
For the 1,603 automatically gradable questions,
the template also includes answer-field definitions, teacher answers, and a
Potential Response Tree (PRT). A
PRT is a question-specific directed acyclic graph of answer-test nodes that
assigns credit and feedback. In plain terms, it is the grading program an instructor writes for one question: each node applies one \emph{answer test}
to the response, such as algebraic equivalence with the teacher answer, then
sets a score and feedback and either stops or passes to another node. We call
the answer-field definitions, evaluated
question variables, teacher answers, answer-test options, and PRT logic the
question's \emph{grading contract}.

\begin{figure*}[t]
  \centering
  \includegraphics[width=\textwidth]{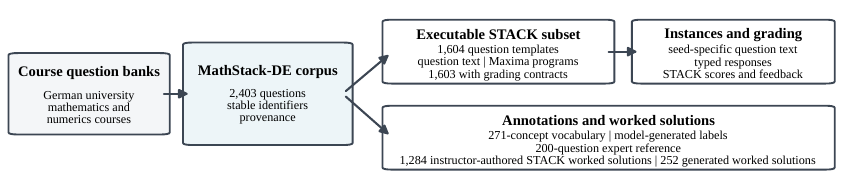}
  \caption{Resource structure. University course question banks form a corpus
  of 2{,}403 questions with stable identifiers and provenance. Its
  1{,}604 STACK question templates preserve executable structure and generate
  seed-specific instances; 1{,}603 support automatic grading. The corpus also
  includes concept labels, an expert reference, and instructor-authored and
  generated worked solutions.}
  \label{fig:pipeline}
\end{figure*}

Throughout this paper, a \emph{question} is one corpus entry with a stable
identifier. For STACK questions, a \emph{question template} is the stored
executable definition, including question text with placeholders and Maxima
code. Rendering a template at a \emph{seed} produces an \emph{instance}:
the seed-specific question text and values that a learner sees.
For automatically gradable questions, STACK reuses that seed to instantiate the
corresponding teacher answers, worked solution, and grading material. Different
instances of one template retain the same question identifier but may differ
numerically. A \emph{teacher answer} is the structured expression STACK uses to
grade an answer field, whereas a \emph{worked solution} explains how to solve
the question. Table~\ref{tab:example} illustrates one question template and two
seed-specific instances. Appendix~\ref{app:terms} collects these terms, and
Appendix~\ref{app:frames} defines the question sets.
Figure~\ref{fig:pipeline} shows the structure of the resource.
The executable corpus is the primary contribution: each STACK template links
German natural-language assessment text to symbolic programs that instantiate questions and to grading contracts that evaluate responses. The corpus also
includes concept labels and generated worked solutions. We use the preserved
grading rules to evaluate model responses.

The contributions are:
\begin{itemize}\itemsep1pt
  \item \textbf{An executable German mathematics corpus.} The resource collects
  questions derived from instructor-developed university course banks and
  preserves the assessment structure of its executable STACK subset.
  \item \textbf{Concept labels and worked solutions.} For labeling and generation
  research, the resource provides an expert-developed vocabulary of
  \nconcepts{} labels, Claude Sonnet 4.6 concept labels for all \nquestions{}
  questions, a blind 200-question expert reference annotated by the vocabulary
  author, supervised baselines, and generated worked solutions with explicit
  review status.
  \item \textbf{Evaluation with authored grading contracts.} Five
  \emph{model profiles} (Section~\ref{sec:hero}) answer four instances of 60
  randomized questions
  under the original grading rules and a prespecified output format,
  showing that two profiles with similar full-credit rates fail differently.
\end{itemize}

\section{Related Work}
\label{sec:related}

\paragraph{Mathematical reasoning resources.}
GSM8K \citep{gsm8k} and MATH \citep{mathds} span grade-school word problems and
competition mathematics, while Omni-MATH \citep{omnimath} targets olympiad-level
reasoning. U-MATH provides 1{,}100 open-ended university mathematics problems,
20\% of them visual \citep{umath}; SciEx includes German and English university
computer-science exams with expert grading \citep{sciex}. Unlike these static benchmarks, other work evaluates models on systematically varied mathematical problems. ASyMOB
\citep{asymob2026} perturbs seed problems with symbolic, numeric, and
equivalence-preserving transformations, and GSM-Plus \citep{gsmplus} adds
eight perturbed variants to each GSM8K test question. GSM-Symbolic
\citep{gsmsymbolic} and VAR-MATH \citep{varmath} rewrite existing benchmark
questions as symbolic templates and evaluate models on repeated
instantiations. MathConstruct \citep{mathconstruct} pairs olympiad-level
problems with problem-specific verifier programs and generated variations,
and VeRA \citep{vera} uses a language model to compile benchmark items into
executable specifications of a template, an input generator, and a
deterministic answer program.
In all of these, the templates, variations, and checks were written for model
evaluation, and a response is compared with a reference answer or passed to a verifier whose verdict is correct or incorrect. \dataset{} instead preserves
course-developed questions whose randomization and grading rules were written
by instructors for assessment, including rules that branch, require a
particular form, or award partial credit.

\paragraph{Multilingual mathematics and concept labeling.}
MGSM \citep{mgsm} includes German translations of grade-school word problems.
MMLU-ProX \citep{mmluprox} and MathMist \citep{mathmist} support parallel
multilingual evaluation; MMLU-ProX includes German. EduMath \citep{edumath}
pairs approximately 16{,}000 questions with multidimensional educational objectives for
mathematical question generation.
Educational concept labeling is typically a large-label-space, multi-label task with
limited supervision \citep{lee2023autotagging}.
MathFish provides 9{,}923 labeled English K--12 problems spanning 366 of a
385-standard curriculum label space and finds that language models struggle
with subtle distinctions between standards \citep{mathfish}; this label
space is finer than the broad topic labels of reasoning benchmarks.
MathStack-DE contributes German university questions with fine-grained
\mbox{concept labels}.

\paragraph{Answer verification and computer-aided assessment.}
Math-Verify provides extraction, parsing, and symbolic comparison for model
outputs \citep{mathverify}. STACK first validates a typed response and then
traverses the question's PRT, whose nodes apply answer tests and whose
branches assign scores and feedback
\citep{stackprt}. Maxima supplies symbolic computation; STACK applies the
authored grading contract. STACK itself supports randomized, automatically
graded questions and comes with a library of more than 4{,}200
questions, organized as examples, templates, and collections
\citep{stacklibrary}. The public TH K{\"o}ln Digitaler Aufgabenpool
\citep{thkoelnpool} is a German pool that includes STACK questions; 391 of
our questions come from it. \citet{riyantoko2026} study model-assisted
authoring of new STACK questions that are validated with a CAS and imported
into STACK; this corpus instead preserves the grading rules of existing course
questions. The STACK library and the TH K{\"o}ln pool
distribute questions with their grading contracts for teaching, whereas
\dataset{} adds 2{,}011 German course-bank
questions and is packaged as
a versioned research corpus
with stable identifiers, concept labels, executable validation, and
evaluation splits.

\section{Corpus}
\label{sec:construction}

\subsection{Scope}

The corpus (Table~\ref{tab:overview}) derives primarily from instructor-developed material used in
university-level mathematics and numerics courses across multiple departments
and degree programs. It
contains \nquestions{} uniquely identified questions: 391 come from the
public TH K\"oln Digitaler Aufgabenpool (317 of them STACK questions), 2{,}011
from three contributed course banks, and one question was independently written for this project. For \nsolutions{} questions, the source collections contain a substantive instructor-authored worked
solution or explanatory feedback (1{,}043 written by the second author). The release also adds generated worked
solutions (Section~\ref{sec:worked}).

\begin{table}[t]
\centering
\small
\begin{tabular}{@{}p{0.70\columnwidth}r@{}}
\toprule
Questions & \nquestions{} \\
STACK questions & \nstack{} \\
\quad with detected randomization code & 1{,}081 \\
Question types & 13 \\
Instructor-authored solution or explanatory feedback & \nsolutions{} \\
\quad substantive STACK worked solution & 1{,}284 \\
Generated worked solutions & \nreleasedgeneratedgf{} \\
Concept labels / thematic groups & \nconcepts{} / \ncodes{} \\
\bottomrule
\end{tabular}
\caption{Corpus composition. Executable-grading and randomized-instance claims
apply to the STACK
subset. Randomization is counted by static \texttt{rand}-call detection, not
by checking whether every seed produces a distinct instance.
Appendix~\ref{app:types} gives the full type distribution.}
\label{tab:overview}
\end{table}

\subsection{Question Contents}

\dataset{} is released under CC BY-SA 4.0, with exceptions recorded per
question. The release includes only media we can redistribute and records
third-party licenses and attribution for each file.

Each question has one stable identifier, irrespective of how many instances it
can generate. STACK questions retain their Maxima variables, answer-field
definitions, teacher answers, and PRTs where present. Of the \nstack{} STACK
questions, \nprtquestions{} are automatically gradable; the remaining question
uses a free-text response for manual assessment. Non-STACK
questions use response descriptions and structured answer keys appropriate to
their question types.

The release separates STACK question templates from seed-specific instances.
Public instances contain the rendered question text and the names and types
of the answer fields;
paired key-bearing instances, also released, add their teacher answers, worked
solutions, and grading contracts.

\subsection{From Question Template to Instance}

Table~\ref{tab:example} follows one question template through execution. The
template contains placeholders and a short Maxima program; STACK
evaluates it at a seed and substitutes the values into the question text shown to
learners, the teacher answer, and the worked solution.

\begin{table*}[t]
\centering
\small
\setlength{\tabcolsep}{7pt}
\begin{tabular}{p{.34\textwidth}p{.25\textwidth}p{.25\textwidth}}
\toprule
\textbf{Question template} &
\shortstack[l]{\textbf{Instance A}\\seed 578246} &
\shortstack[l]{\textbf{Instance B}\\seed 9202} \\
\midrule
\textbf{Question text (German):} Stellen Sie die Gleichung um, sodass eine
Potenzgleichung $a^x=b$ entsteht:
$\log_a(b)=x\ \Leftrightarrow\ \underline{\hspace{.8cm}}$.\par\smallskip
\textbf{English:} Rearrange the equation to obtain $a^x=b$.\par\smallskip
\textbf{Maxima variables:}\par
\texttt{a: rand\_with\_step(2,7,1);}\par
\texttt{b: rand\_with\_step(8,14,1);}\par
\texttt{sol: a\string^x=b;}
&
$\log_5(10)=x\ \Leftrightarrow\ \underline{\hspace{1.3cm}}$\par\smallskip
\textbf{Evaluated variables:}\par
\texttt{a: 5; b: 10;}\par
\texttt{sol: 5\string^x=10;}\par\smallskip
\textbf{Teacher answer:} $5^x=10$
&
$\log_2(11)=x\ \Leftrightarrow\ \underline{\hspace{1.3cm}}$\par\smallskip
\textbf{Evaluated variables:}\par
\texttt{a: 2; b: 11;}\par
\texttt{sol: 2\string^x=11;}\par\smallskip
\textbf{Teacher answer:} $2^x=11$ \\
\bottomrule
\end{tabular}
\caption{One STACK question template and two seed-specific instances. The
instances retain the same question identifier.}
\label{tab:example}
\end{table*}

The question template has one algebraic answer field and a one-node PRT. Its
\texttt{AlgEquiv} test, STACK's algebraic-equivalence answer test, awards full
credit when the response is equivalent to \texttt{sol} and zero otherwise. The worked solution is rendered at the same seed; for seed 9202 it begins with $\log_2(11)=x$.

\section{Executable Grading and Validation}
\label{sec:validation}

\subsection{STACK Grading}
\label{sec:stack-grading}

\begin{figure*}[t]
\centering
\includegraphics[width=\textwidth]{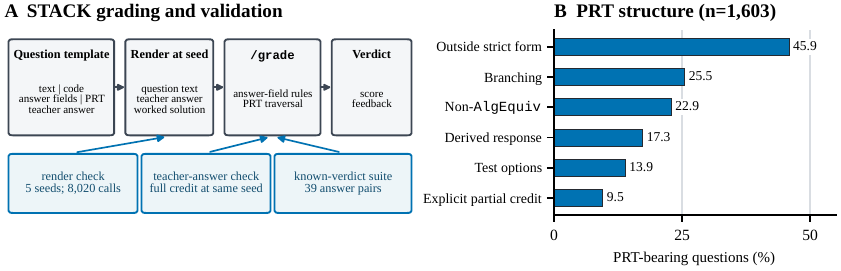}
\caption{Executable grading and corpus-wide PRT structure. Panel A shows the
STACK grading path and our validation checks. Black-framed boxes are existing STACK processing replayed locally; blue-framed boxes are our checks. Panel B reports
overlapping structural features among the \nprtquestions{} questions with a
PRT; ``outside strict direct-equivalence form'' is defined in
Section~\ref{sec:stack-grading}.}
\label{fig:validation}
\end{figure*}

Figure~\ref{fig:validation} shows the grading path. The
\texttt{/grade} endpoint of the STACK API
receives the question-template XML, a seed, and a response, then
applies the full grading contract to the response: input validity,
answer-test options, and the path through the PRT that the response takes,
including partial-credit branches \citep{stackprt,stackapi}. A PRT returns a score between 0 and 1:
1 is full credit, 0 is no credit, and a value strictly between them is partial
credit. The resulting verdict reflects the authored grading
contract rather than a standalone Maxima equivalence comparison.
Throughout the experiments, grading ran locally in the same frozen STACK
environment with a version-matched GoeMaxima service \citep{goemaxima}.

The simplest contract checks only algebraic equivalence with the teacher answer, as in Table~\ref{tab:example}.
A question has \emph{strict direct-equivalence form} when every answer field
maps one-to-one to a PRT containing one terminal \texttt{AlgEquiv} node with
default simplification, no test options, and binary scores of 1 or 0.
Under this operational definition,
\nprtcomplex{}/\nprtquestions{} (45.9\%) PRT-bearing questions contain richer
logic. This is a structural classification of the authored PRTs, not an
impossibility claim about alternative graders.
Selected overlapping features in Figure~\ref{fig:validation}B include branching
(\nprtbranching{} questions), non-\texttt{AlgEquiv} answer tests
(\nprtnonalgequiv{}), derived response expressions (\nprtderived{}), test
options (\nprttestoptions{}), and explicit partial credit
(\nprtpartialcredit{}). \emph{Branching} means that the outcome of one node
leads to a further node (Appendix~\ref{app:pilot} traces three such PRTs). A
non-\texttt{AlgEquiv} test checks something other
than algebraic equivalence, such as a numerical tolerance, a factored form,
or an antiderivative up to its constant. A \emph{derived response expression}
means
that a node tests a quantity computed from the response, not the response as
typed. A \emph{test option} is a parameter of a test, such as the tolerance.
\emph{Explicit partial credit} means that a node assigns a score strictly
between 0 and 1. In each of these cases, comparing a response with one
teacher answer does not reproduce the complete \mbox{authored contract}.

\vspace{1.5ex plus 0.5ex minus 0.2ex}\noindent\begin{minipage}[t]{\columnwidth}
\paragraph{Example: alternative valid roots.}
At seed 9201, one question asks for any fifth root of $-8i$.\par
\vspace{12.0pt}\noindent{\small
\begin{tabular}{@{\hspace{0.8em}}l@{\quad}l@{}}
Teacher answer & $2^{3/5}\,(\cos(\pi/10)-i\sin(\pi/10))$\\
Gemma 4-31B & $2^{3/5}\,(\cos(3\pi/10)+i\sin(3\pi/10))$
\end{tabular}}\par
\vspace{12.0pt}\noindent
The response is a distinct valid root. Direct
comparison with the teacher answer rejects it, and so do SymPy and
Math-Verify when given only that key. The PRT does not use the teacher answer:
its feedback variables, Maxima code that runs before the node, raise the
response to the fifth power numerically and
set a flag to 1 when the result lies within $10^{-10}$ of $-8i$; its single
node tests that flag with \texttt{AlgEquiv} against 1 and awards full credit.
\end{minipage}

\subsection{Validation Checks}

\paragraph{Five-seed render audit.}
The audited corpus was parsed, instantiated, and rendered for every STACK
question at each of five seeds with STACK 4.12.0 and Maxima 5.44.0;
all \nrendercalls{} render calls succeeded. This checks Maxima syntax and
seed-dependent rendering.

\paragraph{Known-verdict sanity check.}
A suite of hand-constructed answer pairs with known verdicts checks the STACK
environment that grades the model responses
(Appendix~\ref{app:known-verdict}).

\paragraph{Teacher answers and worked solutions.}
A \emph{round-trip check} renders an instance and submits its teacher answer
to \texttt{/grade} at the same seed, where the contract should return full
credit. For the instance packaged with each of the \nprtquestions{} gradable
questions, the teacher answer receives full credit for all but
\nroundtripexceptions{}; for these \nroundtripexceptions{}, it receives partial
or zero credit, or grading returns no score. The release
marks them (\texttt{roundtrip\_ok} is false), and none of them occurs in our
model study, in which every instance passed the check. Separately, a checker verified
agreement between the displayed solution result and the teacher answer for 951
of the 1{,}284 STACK questions with substantive worked solutions. The remaining
solutions could not be validated automatically and are left unverified rather
than treated as incorrect.

\subsection{Generating Missing Worked Solutions}
\label{sec:worked}

Claude Sonnet 4.6 \citep{sonnet46} received
the placeholder form of each question, three rendered instances, answer-field
names and types, and style examples. It did not receive the PRT or evaluated
Maxima variables, and it received the teacher answer for only 12 questions.
The model returned a German worked
solution and one structured final answer for each answer field.

The final answers of 255 generated solutions
received full STACK credit, and \nreleasedgeneratedgf{} worked solutions met the
release criteria: 111 were approved by the second author, a mathematics
professor, and 141 satisfy
the machine-only criteria stated in Appendix~\ref{app:gf}. Each released solution records its tier (\texttt{release\_tier}) and expert review status. For
machine-only solutions, the automated checks confirm that STACK awards full credit for the final answer. They do not verify the derivation.

\section{Concept Labeling and Baselines}
\label{sec:annotation}

Every question in the corpus carries zero or more \emph{concept labels} from a
fixed vocabulary of \nconcepts{} entries. A concept label names mathematical knowledge or a method: 85 of the
\nconcepts{} labels name methods, and the
others name objects, properties, classes of functions, or theorems. The
question in Table~\ref{tab:example}, for example, carries the single label
GRDL.04 (\emph{Logarithmengesetze}, laws of logarithms). The labels record
what solving a question requires, which its grading contract does not state.
We distinguish three sources of labels: Claude Sonnet 4.6 labeled all
\nquestions{} questions (Section~\ref{sec:vocab}), the vocabulary author
labeled 200 questions without seeing the model's labels
(Section~\ref{sec:reference}), and classifiers trained on
the model-generated labels test whether such labels can be learned from
the learner-visible question text and answer options
(Section~\ref{sec:baselines}). All reported scores quantify
agreement with the expert reference described below.

\subsection{Vocabulary and Labeling Policy}
\label{sec:vocab}

Labeling uses a fixed, expert-developed vocabulary. It
contains \nconcepts{} concept labels organized into \ncodes{} thematic groups.
Each label has a stable ID and a German name; its group is the prefix of the
ID, for example GRDL (\emph{Grundlagen}, fundamentals) in GRDL.04.
Appendix~\ref{app:groups} lists all \ncodes{} groups. The released vocabulary contains
20 short definitions that clarify the
intended usage scope of particular labels. The labeling policy requires the
most specific applicable label, adds a broader label only when it is
independently required, and imposes no target number of labels.

The corpus-scale run used Claude Sonnet 4.6 at temperature zero. The model
had to return a list of entries from the 271-entry vocabulary; a German prompt
held the labeling policy and the vocabulary under its group headings. For each of the \nstack{} STACK questions, the model received the
question rendered at Maxima seed 42; the 799 other questions have no seed, and
the model received their stored question text. In both cases it also received
the visible answer options and a worked solution when available
(Appendix~\ref{app:infoboundary}): the instructor-authored solution or
explanatory feedback where one exists (\nsolutions{} questions of all types)
and, for 255 STACK questions without one, generated
solution text whose structured final answer had passed the stated final-answer
checks; those checks did not validate every explanatory step. The other 574
questions were labeled without a worked solution. The release records which
of these inputs each question received. Generated solutions were supplied for
36 of the 200 expert-reference
questions. Sonnet produced those solutions in the separate procedure described
in Section~\ref{sec:worked}; the expert assigned reference labels
independently.

The output contains \nsilverassignments{} assignments across
\nsilvertagged{} questions. For \nsilverempty{} questions, the output contains
a permitted empty label list, indicating that no vocabulary entry was selected.
Sonnet selected \nsilverusedconcepts{} of the \nconcepts{} labels. These labels
are released in the \texttt{annotations} configuration, one row per question
(Section~\ref{sec:release}).

\subsection{Expert Reference and Agreement}
\label{sec:reference}

Source-bank categories are provenance labels inherited from the contributing
course question banks. We use 200 STACK questions as the expert reference: a
140-question probability sample drawn by proportional stratification over
these categories, and a separate 60-question diagnostic
sample chosen to improve vocabulary coverage. The second author, a
mathematics professor, developed the 271-label vocabulary and its scope
definitions and annotated the 200-question expert reference.
The reference labels were assigned
without seeing the model-generated labels. The reported
scores therefore quantify agreement with the vocabulary author's application
of the documented labeling policy.
Concept labels are defined for a question and are intended to apply across its
instances. The expert annotated independently rendered instances, whereas
Sonnet received seed-42 renderings; the expert's instances were not recorded,
so agreement is \mbox{evaluated} per question.
Population estimates weight the 140-question sample by inverse inclusion
probability \citep{horvitz1952} and refer to the labeling population of
1{,}574 STACK questions defined in Appendix~\ref{app:frames} (all but 30 of
the \nstack{} STACK questions); the diagnostic sample is excluded from these estimates. Confidence
intervals resample whole questions \citep{fieldwelsh2007} within these
source-bank-category strata.
The complete 200-question reference, with sample membership and design weights,
is in the \texttt{expert\_reference} configuration.

Against the expert reference, the Sonnet concept labels achieve
design-weighted precision, recall, and micro-F1 of
\nsilverprecision\%, \nsilverrecall\%, and \nsilverfone\% across the full vocabulary of 271 concepts (95\% F1 CI [\nsilvercilow, \nsilvercihigh]).
Mean per-question F1 is \nsilverexamplefone\%, and
\nsilverexactsets{}/140 label sets match exactly. On the design-weighted
probability sample, the model assigns
\nsilvercardinality{} concept labels per question, compared with
\nexpertcardinality{} in the expert reference. This difference is consistent
with over-selection
contributing to its lower precision. For a coarser comparison, we replace each
concept label by its thematic group, that is, by the prefix of its ID, reduce
each prediction and
reference set to binary group presence, and recompute the same design-weighted
micro-F1. The resulting thematic-group agreement
reaches \nsilvergroupfone\%. Both values characterize agreement with the expert
reference under the documented policy; inter-expert reliability and a human
agreement ceiling are outside this study.

\subsection{Learnability Baselines}
\label{sec:baselines}

\begin{table}[b]
\centering
\scriptsize
\setlength{\tabcolsep}{2.8pt}
\begin{tabular}{lrrrr}
\toprule
System & P & R & F1 [95\% CI] & Diag.\ F1 \\
\midrule
Prevalence & \nfrequencyprecision{} & \nfrequencyrecall{} &
\nfrequencyfone{} [\nfrequencycilow,\nfrequencycihigh] & \nfrequencydiag{} \\
TF--IDF LR & \ntfidfprecision{} & \ntfidfrecall{} &
\ntfidffone{} [\ntfidfcilow,\ntfidfcihigh] & \ntfidfdiag{} \\
GBERT-base & \ngbertprecision{} & \ngbertrecall{} &
\ngbertfone{} [\ngbertcilow,\ngbertcihigh] & \ngbertdiag{} \\
ModernGBERT-1B & \nmodernprecision{} & \nmodernrecall{} &
\nmodernfone{} [\nmoderncilow,\nmoderncihigh] & \nmoderndiag{} \\
Sonnet & \nsilverprecision{} & \nsilverrecall{} &
\nsilverfone{} [\nsilvercilow,\nsilvercihigh] & \nsilverdiag{} \\
\bottomrule
\end{tabular}
\caption{Concept agreement with the single-expert reference. P/R/F1 are
design-weighted percentages on the 140-question probability sample. Intervals use
10{,}000 bootstrap samples within source-bank-category strata: question-level samples
for Sonnet and near-duplicate-group samples for the trained baselines.
``Diag.'' is unweighted micro-F1 on the separate 60-question diagnostic
sample.}
\label{tab:tagging}
\end{table}

We evaluate whether classifiers trained on model-generated labels transfer to the expert reference on unseen questions. To prevent leakage, questions with matching
normalized names or identical or highly similar learner-visible text share a
group (Appendix~\ref{app:tagging}). We exclude the 200 reference questions and
83 additional group members from training and development. The remaining split
contains 1{,}802 training and 318 development questions, with no question-ID or
group overlap with the reference and no text pair at or above the .90 similarity
threshold. Encoder input contains only the learner-visible question text (the
seed-42 rendering for STACK questions, the stored text otherwise) and answer
options, never worked solutions, Maxima programs, grading logic, or
expert concept labels. TF--IDF regularization, encoder checkpoints, and global
decision thresholds were selected only on the development split using
model-generated labels.

The prevalence baseline predicts one fixed label set for every question by
thresholding training-set concept prevalences. Table~\ref{tab:tagging} compares
it with a word-and-character TF--IDF one-vs-rest logistic regression and the
German pretrained encoders \texttt{deepset/gbert-base} \citep{gbert} and
\texttt{LSX-UniWue/ModernGBERT\_1B} \citep{moderngbert}. It also reports Sonnet, the zero-shot
annotator that produced the corpus-scale labels. This row provides context rather
than a controlled comparison: Sonnet's prompt included the labeling policy,
vocabulary definitions, and available worked solutions but no labeled question
demonstrations; the supervised baselines used only the learner-visible content
described above.

ModernGBERT-1B yields the highest supervised point estimate at
\nmodernfone{}\% design-weighted micro-F1. In paired bootstraps stratified by
source-bank category and clustered by near-duplicate group, its difference from
TF--IDF is \nmodernminustfidf{} points (95\% CI
[\nmodernminustfidfcilow{}, \nmodernminustfidfcihigh{}]); its difference from
GBERT is \nmodernminusgbert{} points (95\% CI
[\signed{\nmodernminusgbertcilow}, \nmodernminusgbertcihigh{}]). These intervals quantify uncertainty due to question sampling, conditional on a single trained checkpoint per encoder. They support transfer beyond the lexical baseline but do not establish
a reliable advantage over GBERT. ModernGBERT's diagnostic F1 remains close to
TF--IDF and GBERT, and all three score zero on the \nsupportzero{} labels with
no positive training examples (Table~\ref{tab:support}).

\section{Outcome Consistency Across Instances}
\label{sec:hero}

A \emph{model profile} is a model with fixed quantization, reasoning mode, and
decoding settings. Results describe complete profiles rather than isolated
model weights. We examine how consistently each profile receives full credit
across instances generated from the same question template.
Each instance was answered in a separate model call, so cross-instance
disagreement combines numerical changes with call-to-call variability.

\begin{figure*}[t]
  \centering
  \includegraphics[width=\textwidth]{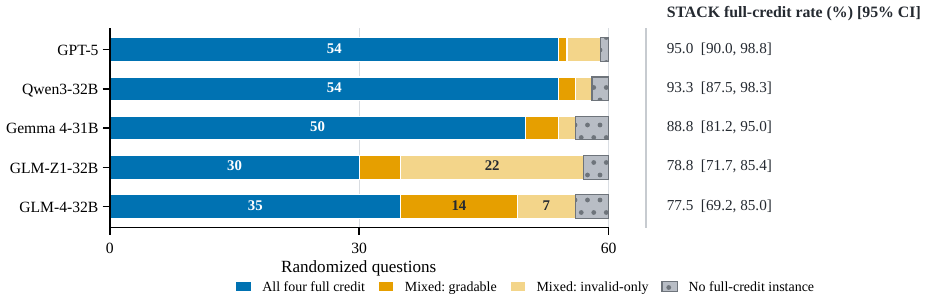}
  \caption{Outcomes across four separately answered instances of each
  question; disagreement between instances includes call-to-call variability
  (Table~\ref{tab:replicate-disagreement}). Bars partition 60 questions into four categories: full credit on all four instances, mixed with a gradable non-full-credit response, mixed only through invalid output, and no full-credit instance. The mixed subdivision is post hoc; the
  prespecified scoring, which counts invalid output as a non-full-credit
  outcome, remains primary. The STACK full-credit rate with a 95\%
  question-clustered interval appears at right; exact counts and replicate results are in
  Appendix~\ref{app:variant-details}.}
  \label{fig:hero}
\end{figure*}

\subsection{Experimental Setup}

\paragraph{Question sample.}
We use 60 randomized questions that have one algebraic answer field, only
\texttt{AlgEquiv} tests, and no images (Appendix~\ref{app:frames}). Each
yielded four distinct valid instances within at most 12 seeds; an
instance was valid when its rendered prompt was distinct from the question's
other instances and its teacher answer earned full credit at that seed. At
most four questions come from any one source-bank category, so the
17-category sample is not proportional to category size.
The 60 questions are a prespecified demonstration set, not a
corpus estimate: the remaining 1{,}543 gradable questions include eligible
questions that were not selected and questions with other answer tests or
several answer fields.

Restricting questions to one algebraic answer field lets each extracted
expression be submitted unchanged to one PRT, at the cost of coverage. Of the 60
questions, 34 have the
strict direct-equivalence form of Section~\ref{sec:stack-grading} and 26
contain richer PRT logic. Overlapping features include 20 branching contracts, 13 derived response expressions, eight questions with
partial credit, and one with test options. Thus, all sampled answer-test nodes
are \texttt{AlgEquiv}, but the sample is not limited to questions in strict
direct-equivalence form.

\paragraph{Model profiles.}
Table~\ref{tab:models} lists the five evaluated profiles: four models ran
locally through Ollama \citep{ollama} with \texttt{Q4\_K\_M} quantization, and GPT-5
(snapshot 2025-08-07) was accessed through OpenAI's API. The profiles were
fixed before data collection. Each profile ran with its own sampling settings,
so the study compares complete profiles and does not isolate the effect of the
model weights. Each profile received the same German question
text and was instructed to return one Maxima expression between
\texttt{<answer>} tags. A
\emph{format failure} is a returned response without these tags, and a
\emph{STACK-ungradable} response is an extracted answer that STACK does not
accept as valid input; we call both \emph{invalid output}. Invalid
outputs count as non-full-credit outcomes and did not trigger a new
request.

\paragraph{Grading and diagnostics.}
The primary outcome is the score returned by the STACK \texttt{/grade} endpoint for the
corresponding question-template XML and seed; a response receives full credit
only if it is gradable and the PRT returns a score of~1. Partial scores are
retained separately from full credit; no response in the original 60-question study received
one, so every gradable response scored 0 or 1.
Appendix~\ref{app:variant-details} reports
\emph{secondary diagnostics}: normalized exact matching, SymPy 1.14.0
\citep{sympy}, and Math-Verify 0.9.0 \citep{mathverify} applied to the same
responses and compared with the STACK verdict. These diagnostics do not affect STACK scores.
Both symbolic checkers read a response through the same conversion bridge,
which parses Maxima-like scalar expressions: SymPy compares the parsed
expressions directly, whereas
Math-Verify receives LaTeX generated from them. A response that the bridge
cannot read gets no verdict instead of a rejection, so the diagnostics share
conversion coverage rather than testing independent input-conversion pipelines.

Full-credit-rate intervals use 2{,}000 bootstrap samples clustered by question
\citep{fieldwelsh2007}. To measure disagreement on unchanged prompts, the
first two instances of 12 questions received two additional responses each
(Appendix~\ref{app:variant-details}).

\subsection{Results}

\paragraph{Full-credit rate and consistency.}
STACK full-credit rates on the four instances range from 77.5\% to 95.0\%
(Figure~\ref{fig:hero}). As a direct measure of consistency, the number of
questions that receive full credit on all four instances is 54, 54, 50, 30,
and 35 of 60 for GPT-5, Qwen3, Gemma~4, GLM-Z1, and GLM-4. The two GLM profiles
show how similar aggregate rates can conceal different failure patterns. GLM-4 has a slightly lower response-level
full-credit rate but more questions receiving full credit on all four
instances; its mixed cases more often include a gradable non-full-credit
response, whereas GLM-Z1's mixed cases are dominated by invalid output,
especially format failures. This contrast describes complete profiles under
the prespecified output format; it does not show that GLM-Z1's mathematics is
less consistent. When answers are recovered from GLM-Z1's format failures by
fixed rules and regraded post hoc, its full-credit rate rises from 78.8\% to
as much as 90.0\% and the number of questions with full credit on all four instances from 30 to as many as 49
(Table~\ref{tab:extraction-sensitivity}; decomposition in
Table~\ref{tab:outcome-decomposition}, Appendix~\ref{app:variant-details}).
Only GLM-Z1's format failures were recovered and regraded, so we do
not rank profiles under a tolerant rule.

On the 12-question replicate subset, every confidence interval for the
difference between disagreement across instances and on repeated prompts
includes zero. The experiment therefore does not establish that changing the
instance adds disagreement beyond the variability of repeated calls on the
same prompt (Appendix~\ref{app:variant-details}).

\paragraph{Checker diagnostic.}
Among all 1{,}440 responses, replicates included, normalized exact matching
against the teacher answer rejects 580 of the
1{,}254 responses that STACK awards full credit and accepts none that STACK
scores zero. Of these 580, SymPy accepts 361, rejects 25, and returns no
verdict for 194 that the bridge does not read (Math-Verify: 362, 24, and 194).
On covered responses from richer contracts, SymPy and Math-Verify
each disagree
with STACK on 6.0\% (24 of 403). All 24 Math-Verify disagreements and 24 of 25 SymPy
disagreements overall occur on three questions whose PRTs transform the
submitted response before comparison. This shows that such mismatches
occur, not how common they are across the corpus.
{\widowpenalty=10000\par}

\paragraph{Post-hoc pilot.}
A pilot on 20 selected single-field questions with
non-\texttt{AlgEquiv} tests (400 responses, Appendix~\ref{app:pilot})
illustrates further mechanisms: 36 responses earn partial
credit for an antiderivative without its constant; exact matching rejects 139
of 260 full-credit responses; and both symbolic checkers accept nine
responses that the contracts score zero, of which the second author judged
six zero scores intended (a required form) and \mbox{three unintended}.

\section{Release}
\label{sec:release}

\dataset{} version \releaseversion{} is available at \dataseturl{} (DOI
\datasetdoi{}); the code is available at \codeurl{}. The release provides
source questions, concept labels, the expert
reference, paired solving data with and without grading material, and
\nreleasedgeneratedgf{} generated worked solutions with row-level review
status. Concept labels are in the \texttt{annotations} configuration, keyed
by the question identifier \texttt{rc\_id}, not in the STACK questions' Moodle XML. The data
use CC BY-SA 4.0, with exceptions recorded per question, and the code uses
the MIT license.
Appendix~\ref{app:reproducibility} lists the \mbox{supporting artifacts}.

\section{Conclusion}

\dataset{} contains \nquestions{} German university mathematics questions,
including \nstack{} STACK questions, of which \nprtquestions{} are automatically
gradable. The resource also provides concept labels and worked solutions. It
preserves the connection between natural-language questions, symbolic
programs, and authored grading rules. Under these rules and the prespecified
output format, two similarly scoring profiles fail differently.

\label{end:main}
\section*{Limitations}

\paragraph{Corpus and evaluation scope.}
\dataset{} reflects the contributing German university mathematics and
numerics courses. The model study deliberately evaluates four
instances of 60 questions with one answer field across 17 source-bank categories. Of these, 26
contain branching, derived response expressions, partial credit, or test
options; non-\texttt{AlgEquiv} tests remain outside the main study. The
post-hoc pilot in Appendix~\ref{app:pilot} adds 20 selected single-field
questions with such tests but is not a prevalence estimate. Questions with
multiple answer fields remain untested. The reported
full-credit rates describe this evaluation set rather than a corpus-wide
average. Comparisons apply to complete model profiles, not to isolated
architecture effects. Some contributed-bank questions are adapted from a public
course or the STACK question library or closely match TH K{\"o}ln pool
questions in the corpus; further overlap with these or other public pools was
not audited.

\paragraph{Transfer and conventions.}
Question text is German only, and the curricular concentration in the
contributing engineering programs limits transfer to other curricula and
languages. Media are released only where rights are cleared; 80 question
texts contain images, and about half of the images carry alternative text, so
text-only use of these questions is limited. The public
instances of the 88 questions with selection inputs do not list the choices,
which the templates define (details of both in
Appendix~\ref{app:reproducibility}). Authored grading
contracts
encode instructor-specific conventions, such as a required answer form, a
numerical tolerance, or a forbidden operator; full credit means acceptance
under those conventions, which are not universal mathematical or pedagogical
standards.

\paragraph{Validation scope.}
Automated validation checks rendering, executability, and final-answer grading
under the authored contracts. Full credit establishes acceptance by a contract,
not independent mathematical validation of the question, teacher answer,
grading rule, or worked derivation. When a worked solution exposes a
recoverable final expression, automated checks can compare it with the teacher
answer, but they cannot establish that every intermediate step is logically
valid, complete, or pedagogically effective. These checks also do not
constitute exhaustive linguistic proofreading of the preserved German text,
and no English translations of the question text are provided.

\paragraph{Diagnostic scope.}
The 12-question replicate comparison does not separate instance effects from
call-to-call variability: every cross-instance-minus-same-prompt interval
includes zero. With only 12 questions the comparison has little power, so
these intervals are not evidence that such an effect is absent
(Appendix~\ref{app:variant-details}). SymPy and Math-Verify results are conditional on the
shared conversion bridge's 61.9\% coverage and do not measure either library
across its full native input domain.

\paragraph{Concept-label scope.}
Corpus-scale concept labels are model-generated. Because the
vocabulary author produced the expert reference, it reflects one reading of
the label scopes. Agreement among independent experts was not
estimated. With one annotator, the reported agreement cannot separate model
errors from ambiguity in the label scheme, and it establishes no human
ceiling. The expert and the model labeled independently rendered instances.
Because annotator and rendering differ together, the design does not isolate
seed sensitivity. The agreement estimates apply to the 1{,}574-question STACK
labeling population; they do not validate the model-generated labels for the 799
non-STACK questions or the 30 STACK questions outside that population
(Appendix~\ref{app:frames}). Sparse support across the 271-label vocabulary limits
per-concept conclusions. Each encoder was trained with one random seed, so
training-run variance is \mbox{not estimated}.

\section*{Ethics Statement}

The corpus contains instructor-developed teaching material and no student data.
Questions are credited to their source and worked solutions to any recorded
author (Appendix~\ref{app:reproducibility}).
Contributed course collections are redistributed with rights-holder
authorization;
questions from the TH K{\"o}ln Digitaler Aufgabenpool are used under CC BY-SA 4.0
\citep{thkoelnpool}, and 22 questions adapted from Google's Machine Learning
Crash Course under CC BY 4.0 \citep{googlemlcc}.
The dataset is distributed under CC BY-SA 4.0; licenses and attribution are
recorded per question and per third-party media file. Model-generated content is marked
as such, and its review status is recorded. Because the key-bearing data expose teacher
answers and grading logic, instructors should not deploy released questions
unchanged in high-stakes assessments.

\section*{Acknowledgments}

We thank the Curriculum Innovation Hub (CIH) of HTW Berlin for the course
question banks, the SKATING project of Hochschule Karlsruhe for STACK
questions shared under CC~BY-SA~3.0~DE, TH K{\"o}ln for the openly licensed
Digitaler Aufgabenpool Mathematik \citep{thkoelnpool}, and the Deutsches
Zentrum f{\"u}r digitale Aufgaben in der Hochschullehre (DZdA) for supporting
this work. Appendix~\ref{app:ai} describes our use of AI.

\bibliography{refs}

\begin{thebibliography}{43}
\providecommand{\natexlab}[1]{#1}

\bibitem[{Akhtar et~al.(2024)Akhtar, Benjelloun, Conforti, Foschini, Gijsbers,
  Giner-Miguelez, Goswami, Jain, Karamousadakis, Krishna, Kuchnik, Lesage,
  Lhoest, Marcenac, Maskey, Mattson, Oala, Oderinwale, Ruyssen, Santos, Shinde,
  Simperl, Suresh, Thomas, Tykhonov, Vanschoren, Varma, van~der Velde, Vogler,
  Wu, and Zhang}]{croissant}
Mubashara Akhtar, Omar Benjelloun, Costanza Conforti, Luca Foschini, Pieter
  Gijsbers, Joan Giner-Miguelez, Sujata Goswami, Nitisha Jain, Michalis
  Karamousadakis, Satyapriya Krishna, Michael Kuchnik, Sylvain Lesage, Quentin
  Lhoest, Pierre Marcenac, Manil Maskey, Peter Mattson, Luis Oala, Hamidah
  Oderinwale, Pierre Ruyssen, and 12 others. 2024.
\newblock \href {https://doi.org/10.52202/079017-2610} {Croissant: A metadata
  format for {ML}-ready datasets}.
\newblock In \emph{Advances in Neural Information Processing Systems (Datasets
  and Benchmarks Track)}, volume~37, pages 82133--82148.

\bibitem[{{Anthropic}(2026)}]{sonnet46}
{Anthropic}. 2026.
\newblock \href {https://www.anthropic.com/news/claude-sonnet-4-6} {Introducing
  {Claude Sonnet 4.6}}.
\newblock Anthropic announcement, 17 February 2026.
\newblock \url{https://www.anthropic.com/news/claude-sonnet-4-6}.

\bibitem[{Balunovi{\'c} et~al.(2025)Balunovi{\'c}, Dekoninck, Jovanovi{\'c},
  Petrov, and Vechev}]{mathconstruct}
Mislav Balunovi{\'c}, Jasper Dekoninck, Nikola Jovanovi{\'c}, Ivo Petrov, and
  Martin Vechev. 2025.
\newblock \href {https://proceedings.mlr.press/v267/balunovic25a.html}
  {{MathConstruct}: Challenging {LLM} reasoning with constructive proofs}.
\newblock In \emph{Proceedings of the 42nd International Conference on Machine
  Learning}, volume 267 of \emph{Proceedings of Machine Learning Research},
  pages 2742--2769. PMLR.

\bibitem[{Chan et~al.(2020)Chan, Schweter, and M{\"o}ller}]{gbert}
Branden Chan, Stefan Schweter, and Timo M{\"o}ller. 2020.
\newblock \href {https://doi.org/10.18653/v1/2020.coling-main.598} {{G}erman's
  next language model}.
\newblock In \emph{Proceedings of the 28th International Conference on
  Computational Linguistics}, pages 6788--6796. International Committee on
  Computational Linguistics.

\bibitem[{Cheng et~al.(2025)Cheng, Huang, Zhao, Guo, Lin, Wu, Li, and
  Wang}]{edumath}
Cheng Cheng, Zhenya Huang, GuanHao Zhao, Yuxiang Guo, Xin Lin, Jinze Wu, Xin
  Li, and Shijin Wang. 2025.
\newblock \href {https://doi.org/10.18653/v1/2025.acl-long.628} {From
  objectives to questions: A planning-based framework for educational
  mathematical question generation}.
\newblock In \emph{Proceedings of the 63rd Annual Meeting of the Association
  for Computational Linguistics (Volume 1: Long Papers)}, pages 12836--12856.
  Association for Computational Linguistics.

\bibitem[{Cheng et~al.(2026)Cheng, Liu, Wu, Sun, Yao, Viswanath, Zhang, and
  Huang}]{vera}
Zerui Cheng, Jiashuo Liu, Chunjie Wu, Jiayang Sun, Jianzhu Yao, Pramod
  Viswanath, Ge~Zhang, and Wenhao Huang. 2026.
\newblock \href {https://arxiv.org/abs/2602.13217v3} {{VeRA}: Verified
  reasoning data augmentation at scale}.
\newblock \emph{Preprint}, arXiv:2602.13217v3.

\bibitem[{Chernyshev et~al.(2025)Chernyshev, Polshkov, Stepanov, Myasnikov,
  Artemova, Miasnikov, and Tilga}]{umath}
Konstantin Chernyshev, Vitaliy Polshkov, Vlad Stepanov, Alex Myasnikov,
  Ekaterina Artemova, Alexei Miasnikov, and Sergei Tilga. 2025.
\newblock \href {https://aclanthology.org/2025.gem-1.77/} {{U-MATH}: A
  university-level benchmark for evaluating mathematical skills in large
  language models}.
\newblock In \emph{Proceedings of the Fourth Workshop on Generation, Evaluation
  and Metrics ({GEM}$^2$)}, pages 974--1001. Association for Computational
  Linguistics.

\bibitem[{Cobbe et~al.(2021)Cobbe, Kosaraju, Bavarian, Chen, Jun, Kaiser,
  Plappert, Tworek, Hilton, Nakano, Hesse, and Schulman}]{gsm8k}
Karl Cobbe, Vineet Kosaraju, Mohammad Bavarian, Mark Chen, Heewoo Jun, Lukasz
  Kaiser, Matthias Plappert, Jerry Tworek, Jacob Hilton, Reiichiro Nakano,
  Christopher Hesse, and John Schulman. 2021.
\newblock \href {https://arxiv.org/abs/2110.14168} {Training verifiers to solve
  math word problems}.
\newblock \emph{Preprint}, arXiv:2110.14168.

\bibitem[{de~Moura and Bj{\o}rner(2008)}]{z3}
Leonardo de~Moura and Nikolaj Bj{\o}rner. 2008.
\newblock \href {https://doi.org/10.1007/978-3-540-78800-3_24} {{Z3}: An
  efficient {SMT} solver}.
\newblock In \emph{Tools and Algorithms for the Construction and Analysis of
  Systems}, volume 4963 of \emph{Lecture Notes in Computer Science}, pages
  337--340. Springer.

\bibitem[{Dinh et~al.(2024)Dinh, Mullov, B{\"a}rmann, Li, Liu, Rei{\ss}, Lee,
  Lerzer, Gao, Peller-Konrad, R{\"o}ddiger, Waibel, Asfour, Beigl,
  Stiefelhagen, Dachsbacher, B{\"o}hm, and Niehues}]{sciex}
Tu~Anh Dinh, Carlos Mullov, Leonard B{\"a}rmann, Zhaolin Li, Danni Liu, Simon
  Rei{\ss}, Jueun Lee, Nathan Lerzer, Jianfeng Gao, Fabian Peller-Konrad,
  Tobias R{\"o}ddiger, Alexander Waibel, Tamim Asfour, Michael Beigl, Rainer
  Stiefelhagen, Carsten Dachsbacher, Klemens B{\"o}hm, and Jan Niehues. 2024.
\newblock \href {https://doi.org/10.18653/v1/2024.emnlp-main.647} {{SciEx}:
  Benchmarking large language models on scientific exams with human expert
  grading and automatic grading}.
\newblock In \emph{Proceedings of the 2024 Conference on Empirical Methods in
  Natural Language Processing}, pages 11592--11610. Association for
  Computational Linguistics.

\bibitem[{Field and Welsh(2007)}]{fieldwelsh2007}
C.~A. Field and A.~H. Welsh. 2007.
\newblock \href {https://doi.org/10.1111/j.1467-9868.2007.00593.x}
  {Bootstrapping clustered data}.
\newblock \emph{Journal of the Royal Statistical Society: Series B (Statistical
  Methodology)}, 69(3):369--390.

\bibitem[{Gao et~al.(2025)Gao, Song, Yang, Cai, Miao, Dong, Li, Ma, Chen, Xu,
  Tang, Wang, Zan, Quan, Zhang, Sha, Zhang, Ren, Liu, and Chang}]{omnimath}
Bofei Gao, Feifan Song, Zhe Yang, Zefan Cai, Yibo Miao, Qingxiu Dong, Lei Li,
  Chenghao Ma, Liang Chen, Runxin Xu, Zhengyang Tang, Benyou Wang, Daoguang
  Zan, Shanghaoran Quan, Ge~Zhang, Lei Sha, Yichang Zhang, Xuancheng Ren,
  Tianyu Liu, and Baobao Chang. 2025.
\newblock \href {https://openreview.net/forum?id=yaqPf0KAlN} {{Omni-MATH}: A
  universal olympiad level mathematic benchmark for large language models}.
\newblock In \emph{The Thirteenth International Conference on Learning
  Representations}.

\bibitem[{Gebru et~al.(2021)Gebru, Morgenstern, Vecchione, Vaughan, Wallach,
  Daum{\'e}~III, and Crawford}]{gebru2021}
Timnit Gebru, Jamie Morgenstern, Briana Vecchione, Jennifer~Wortman Vaughan,
  Hanna Wallach, Hal Daum{\'e}~III, and Kate Crawford. 2021.
\newblock \href {https://doi.org/10.1145/3458723} {Datasheets for datasets}.
\newblock \emph{Communications of the ACM}, 64(12):86--92.

\bibitem[{{GoeMaxima Developers}(2026)}]{goemaxima}
{GoeMaxima Developers}. 2026.
\newblock \href {https://github.com/mathinstitut/goemaxima} {{GoeMaxima}: A
  {Maxima} {CAS} server for {STACK}}.
\newblock Software.
\newblock \url{https://github.com/mathinstitut/goemaxima}. Image
  \texttt{mathinstitut/goemaxima:2026042200-latest}.

\bibitem[{{Google}(2023)}]{googlemlcc}
{Google}. 2023.
\newblock \href {https://developers.google.com/machine-learning/crash-course/}
  {{Machine Learning Crash Course}}.
\newblock Online course, Google for Developers.
\newblock Pages as archived on 9 December 2023; the course has since been
  rewritten. Content licensed under CC BY 4.0.
  \url{https://developers.google.com/machine-learning/crash-course/}.

\bibitem[{{Google DeepMind}(2026)}]{gemma4}
{Google DeepMind}. 2026.
\newblock \href {https://gemma.ai/models/gemma-4/model-card/} {{Gemma 4} model
  card}.
\newblock Gemma documentation.
\newblock \url{https://gemma.ai/models/gemma-4/model-card/}.

\bibitem[{Hendrycks et~al.(2021)Hendrycks, Burns, Kadavath, Arora, Basart,
  Tang, Song, and Steinhardt}]{mathds}
Dan Hendrycks, Collin Burns, Saurav Kadavath, Akul Arora, Steven Basart, Eric
  Tang, Dawn Song, and Jacob Steinhardt. 2021.
\newblock \href
  {https://datasets-benchmarks-proceedings.neurips.cc/paper/2021/hash/be83ab3ecd0db773eb2dc1b0a17836a1-Abstract-round2.html}
  {Measuring mathematical problem solving with the {MATH} dataset}.
\newblock In \emph{Proceedings of the Neural Information Processing Systems
  Track on Datasets and Benchmarks}, volume~1.

\bibitem[{{Heriot-Watt University} and {University of
  Edinburgh}(2021)}]{stackref2021}
{Heriot-Watt University} and {University of Edinburgh}. 2021.
\newblock \href
  {https://results2021.ref.ac.uk/impact/1c6a18ba-1fd1-49ae-89d1-a4bdd84c088a}
  {{STACK} -- {O}nline aided assessment of reasoning}.
\newblock Impact case study, Research Excellence Framework 2021, Unit of
  Assessment 10 (Mathematical Sciences).
\newblock
  \url{https://results2021.ref.ac.uk/impact/1c6a18ba-1fd1-49ae-89d1-a4bdd84c088a}.

\bibitem[{Horvitz and Thompson(1952)}]{horvitz1952}
D.~G. Horvitz and D.~J. Thompson. 1952.
\newblock \href {https://doi.org/10.1080/01621459.1952.10483446} {A
  generalization of sampling without replacement from a finite universe}.
\newblock \emph{Journal of the American Statistical Association},
  47(260):663--685.

\bibitem[{Knospe et~al.(2026)Knospe, Schmidt, Schmitz, Graf, Rei{\ss}ner, and
  Schwenk}]{thkoelnpool}
Heiko Knospe, Jan-Philipp Schmidt, Angela Schmitz, Patricia~Maria Graf,
  Jan~Siegfried Rei{\ss}ner, and Andreas Schwenk. 2026.
\newblock \href {https://aufgabenpool.th-koeln.de/pool.php} {{Digitaler
  Aufgabenpool Mathematik -- Kompetenzorientiertes digitales Pr{\"u}fen}}.
\newblock TH K{\"o}ln, public mathematics question pool.
\newblock Licensed under CC BY-SA 4.0.
  \url{https://aufgabenpool.th-koeln.de/pool.php}.

\bibitem[{Kydl{\'i}{\v{c}}ek(2026)}]{mathverify}
Hynek Kydl{\'i}{\v{c}}ek. 2026.
\newblock \href {https://github.com/huggingface/Math-Verify} {{Math-Verify}}.
\newblock Software, version 0.9.0.
\newblock \url{https://github.com/huggingface/Math-Verify}.

\bibitem[{Lee et~al.(2023)Lee, Choi, Lee, Moon, Oh, Jeong, Go, and
  Wallraven}]{lee2023autotagging}
Hyun~Seung Lee, Seungtaek Choi, Yunsung Lee, Hyeongdon Moon, Shinhyeok Oh,
  Myeongho Jeong, Hyojun Go, and Christian Wallraven. 2023.
\newblock \href {https://doi.org/10.18653/v1/2023.findings-acl.137} {Cross
  encoding as augmentation: Towards effective educational text classification}.
\newblock In \emph{Findings of the Association for Computational Linguistics:
  ACL 2023}, pages 2184--2195. Association for Computational Linguistics.

\bibitem[{Li et~al.(2024)Li, Cui, Zhao, Kong, and Bi}]{gsmplus}
Qintong Li, Leyang Cui, Xueliang Zhao, Lingpeng Kong, and Wei Bi. 2024.
\newblock \href {https://doi.org/10.18653/v1/2024.acl-long.163} {{GSM-Plus}: A
  comprehensive benchmark for evaluating the robustness of {LLMs} as
  mathematical problem solvers}.
\newblock In \emph{Proceedings of the 62nd Annual Meeting of the Association
  for Computational Linguistics (Volume 1: Long Papers)}, pages 2961--2984.
  Association for Computational Linguistics.

\bibitem[{Lucy et~al.(2024)Lucy, August, Wang, Soldaini, Allison, and
  Lo}]{mathfish}
Li~Lucy, Tal August, Rose~E. Wang, Luca Soldaini, Courtney Allison, and Kyle
  Lo. 2024.
\newblock \href {https://doi.org/10.18653/v1/2024.findings-emnlp.323}
  {{MathFish}: Evaluating language model math reasoning via grounding in
  educational curricula}.
\newblock In \emph{Findings of the Association for Computational Linguistics:
  EMNLP 2024}, pages 5644--5673. Association for Computational Linguistics.

\bibitem[{{Maxima Project}(2020)}]{maxima}
{Maxima Project}. 2020.
\newblock \href {https://maxima.sourceforge.io/versions.html} {Maxima, a
  computer algebra system}.
\newblock Version 5.44.0. \url{https://maxima.sourceforge.io/versions.html}.

\bibitem[{Meurer et~al.(2017)Meurer, Smith, Paprocki, {\v{C}}ert{\'i}k,
  Kirpichev, Rocklin, Kumar, Ivanov, Moore, Singh, Rathnayake, Vig, Granger,
  Muller, Bonazzi, Gupta, Vats, Johansson, Pedregosa, Curry, Terrel,
  Rou{\v{c}}ka, Saboo, Fernando, Kulal, Cimrman, and Scopatz}]{sympy}
Aaron Meurer, Christopher~P. Smith, Mateusz Paprocki, Ond{\v{r}}ej
  {\v{C}}ert{\'i}k, Sergey~B. Kirpichev, Matthew Rocklin, AMiT Kumar, Sergiu
  Ivanov, Jason~K. Moore, Sartaj Singh, Thilina Rathnayake, Sean Vig, Brian~E.
  Granger, Richard~P. Muller, Francesco Bonazzi, Harsh Gupta, Shivam Vats,
  Fredrik Johansson, Fabian Pedregosa, and 8 others. 2017.
\newblock \href {https://doi.org/10.7717/peerj-cs.103} {{SymPy}: Symbolic
  computing in {Python}}.
\newblock \emph{PeerJ Computer Science}, 3:e103.

\bibitem[{Mirzadeh et~al.(2025)Mirzadeh, Alizadeh, Shahrokhi, Tuzel, Bengio,
  and Farajtabar}]{gsmsymbolic}
Iman Mirzadeh, Keivan Alizadeh, Hooman Shahrokhi, Oncel Tuzel, Samy Bengio, and
  Mehrdad Farajtabar. 2025.
\newblock \href {https://openreview.net/forum?id=AjXkRZIvjB} {{GSM-Symbolic}:
  Understanding the limitations of mathematical reasoning in large language
  models}.
\newblock In \emph{The Thirteenth International Conference on Learning
  Representations}.

\bibitem[{{Ollama Project}(2026)}]{ollama}
{Ollama Project}. 2026.
\newblock \href {https://github.com/ollama/ollama} {Ollama}.
\newblock Software.
\newblock \url{https://github.com/ollama/ollama}.

\bibitem[{{OpenAI}(2025)}]{gpt5}
{OpenAI}. 2025.
\newblock \href {https://developers.openai.com/api/docs/models/gpt-5} {{GPT-5}
  model documentation}.
\newblock OpenAI API documentation.
\newblock Snapshot \texttt{gpt-5-2025-08-07}.
  \url{https://developers.openai.com/api/docs/models/gpt-5}, accessed 19
  November 2026.

\bibitem[{{Qwen Team}(2025)}]{qwen3}
{Qwen Team}. 2025.
\newblock \href {https://huggingface.co/Qwen/Qwen3-32B} {{Qwen3-32B} model
  card}.
\newblock Hugging Face model card.
\newblock \url{https://huggingface.co/Qwen/Qwen3-32B}.

\bibitem[{Riyantoko et~al.(2026)Riyantoko, Funabiki, Brata, Noprianto, Tyas,
  and Prasetya}]{riyantoko2026}
Prismahardi~Aji Riyantoko, Nobuo Funabiki, Komang~Candra Brata, Noprianto,
  Sischa~Wahyuning Tyas, and Dwi~Arman Prasetya. 2026.
\newblock \href {https://doi.org/10.3390/math14142481} {A proposal of a
  mathematics problem generation tool using generative {AI} for {STACK} online
  assessment system}.
\newblock \emph{Mathematics}, 14(14):2481.

\bibitem[{Sangwin(2013)}]{sangwin2013}
Chris Sangwin. 2013.
\newblock \href {https://doi.org/10.1093/acprof:oso/9780199660353.001.0001}
  {\emph{Computer Aided Assessment of Mathematics}}.
\newblock Oxford University Press.

\bibitem[{Shalyt et~al.(2026)Shalyt, Elimelech, and Kaminer}]{asymob2026}
Michael Shalyt, Rotem Elimelech, and Ido Kaminer. 2026.
\newblock \href {https://proceedings.mlr.press/v306/shalyt26a.html} {{ASyMOB}:
  Algebraic symbolic mathematical operations benchmark}.
\newblock In \emph{Proceedings of the 43rd International Conference on Machine
  Learning}, volume 306 of \emph{Proceedings of Machine Learning Research},
  pages 109814--109835. PMLR.

\bibitem[{Shi et~al.(2023)Shi, Suzgun, Freitag, Wang, Srivats, Vosoughi, Chung,
  Tay, Ruder, Zhou, Das, and Wei}]{mgsm}
Freda Shi, Mirac Suzgun, Markus Freitag, Xuezhi Wang, Suraj Srivats, Soroush
  Vosoughi, Hyung~Won Chung, Yi~Tay, Sebastian Ruder, Denny Zhou, Dipanjan Das,
  and Jason Wei. 2023.
\newblock \href {https://openreview.net/forum?id=fR3wGCk-IXp} {Language models
  are multilingual chain-of-thought reasoners}.
\newblock In \emph{The Eleventh International Conference on Learning
  Representations}.

\bibitem[{Sobhani et~al.(2026)Sobhani, Sayeedi, Mohiuddin, Islam, and
  Shatabda}]{mathmist}
Mahbub~E Sobhani, Md. Faiyaz~Abdullah Sayeedi, Tasnim Mohiuddin, Md~Mofijul
  Islam, and Swakkhar Shatabda. 2026.
\newblock \href {https://doi.org/10.18653/v1/2026.findings-eacl.131}
  {{MathMist}: A parallel multilingual benchmark dataset for mathematical
  problem solving and reasoning}.
\newblock In \emph{Findings of the Association for Computational Linguistics:
  EACL 2026}, pages 2524--2550. Association for Computational Linguistics.

\bibitem[{{STACK Project}(2026{\natexlab{a}})}]{stackprt}
{STACK Project}. 2026{\natexlab{a}}.
\newblock \href
  {https://docs.stack-assessment.org/en/Authoring/Potential_response_trees/}
  {Potential response trees}.
\newblock STACK documentation.
\newblock
  \url{https://docs.stack-assessment.org/en/Authoring/Potential_response_trees/}.

\bibitem[{{STACK Project}(2026{\natexlab{b}})}]{stackapi}
{STACK Project}. 2026{\natexlab{b}}.
\newblock \href {https://docs.stack-assessment.org/en/Installation/API/}
  {{STACK API}}.
\newblock STACK documentation.
\newblock The routes are documented in \texttt{api/README.md} of the STACK
  distribution; image \nolinkurl{stackmaths/stackapi:2026042200-latest}.
  \url{https://docs.stack-assessment.org/en/Installation/API/}.

\bibitem[{{STACK Project}(2026{\natexlab{c}})}]{stacklibrary}
{STACK Project}. 2026{\natexlab{c}}.
\newblock \href
  {https://docs.stack-assessment.org/en/STACK_question_admin/Library/} {The
  {STACK} question library}.
\newblock STACK documentation.
\newblock
  \url{https://docs.stack-assessment.org/en/STACK_question_admin/Library/},
  accessed 19 November 2026.

\bibitem[{Wunderle et~al.(2026)Wunderle, Ehrmanntraut, Pfister, Jannidis, and
  Hotho}]{moderngbert}
Julia Wunderle, Anton Ehrmanntraut, Jan Pfister, Fotis Jannidis, and Andreas
  Hotho. 2026.
\newblock \href {https://doi.org/10.63317/4s26zh4i323y} {New encoders for
  {German} trained from scratch: Comparing {ModernGBERT} with converted
  {LLM2Vec} models}.
\newblock In \emph{Proceedings of the Fifteenth Language Resources and
  Evaluation Conference}, pages 10424--10446. ELRA Language Resource
  Association.

\bibitem[{Xuan et~al.(2025)Xuan, Yang, Qi, Zeng, Xiao, Feng, Liu, Xing, Wang,
  Gao, Lu, Jiang, Li, Li, Yu, Dong, Gu, Li, Xie, Juefei-Xu, Khomh, Yoshie,
  Chen, Teodoro, Liu, Goebel, Ma, Marrese-Taylor, Lu, Iwasawa, Matsuo, and
  Li}]{mmluprox}
Weihao Xuan, Rui Yang, Heli Qi, Qingcheng Zeng, Yunze Xiao, Aosong Feng, Dairui
  Liu, Yun Xing, Junjue Wang, Fan Gao, Jinghui Lu, Yuang Jiang, Huitao Li, Xin
  Li, Kunyu Yu, Ruihai Dong, Shangding Gu, Yuekang Li, Xiaofei Xie, and 13
  others. 2025.
\newblock \href {https://doi.org/10.18653/v1/2025.emnlp-main.79} {{MMLU-ProX}:
  A multilingual benchmark for advanced large language model evaluation}.
\newblock In \emph{Proceedings of the 2025 Conference on Empirical Methods in
  Natural Language Processing}, pages 1513--1532. Association for Computational
  Linguistics.

\bibitem[{Yao et~al.(2025)Yao, Cheng, and Tan}]{varmath}
Jian Yao, Ran Cheng, and Kay~Chen Tan. 2025.
\newblock \href {https://arxiv.org/abs/2507.12885v2} {{VAR-MATH}: Probing true
  mathematical reasoning in {LLMs} via symbolic multi-instance benchmarks}.
\newblock \emph{Preprint}, arXiv:2507.12885v2.

\bibitem[{{Z.ai}(2025{\natexlab{a}})}]{glm4}
{Z.ai}. 2025{\natexlab{a}}.
\newblock \href {https://huggingface.co/zai-org/GLM-4-32B-0414}
  {{GLM-4-32B-0414} model card}.
\newblock Hugging Face model card.
\newblock \url{https://huggingface.co/zai-org/GLM-4-32B-0414}.

\bibitem[{{Z.ai}(2025{\natexlab{b}})}]{glmz}
{Z.ai}. 2025{\natexlab{b}}.
\newblock \href {https://huggingface.co/zai-org/GLM-Z1-32B-0414}
  {{GLM-Z1-32B-0414} model card}.
\newblock Hugging Face model card.
\newblock \url{https://huggingface.co/zai-org/GLM-Z1-32B-0414}.

\end{thebibliography}

\clearpage
\appendix
\captionsetup{hypcap=false}
\makeatletter
\widowpenalty=10000
\clubpenalty=10000
\@clubpenalty=\clubpenalty
\makeatother
\raggedbottom

\section{Terminology}
\label{app:terms}

Table~\ref{tab:terms} collects the distinctions used throughout the paper.

\begingroup
\medskip
\centering
\scriptsize
\setlength{\tabcolsep}{2.5pt}
\begin{tabular}{@{}>{\raggedright\arraybackslash}p{0.24\columnwidth}>{\raggedright\arraybackslash}p{0.35\columnwidth}>{\raggedright\arraybackslash}p{0.32\columnwidth}@{}}
\toprule
Term & Meaning & Release field or artifact \\
\midrule
Question & One corpus entry with a stable identifier. & \texttt{rc\_id} \\
Question template & The stored executable STACK definition, including question
text with placeholders and Maxima code. Automatically gradable templates also
contain answer-field definitions, teacher answers, and PRT logic. &
Template-bearing fields in \texttt{source} \\
Instance & The seed-specific form produced from a question template. &
\texttt{variant\_id} \\
Teacher answer & The structured expression that STACK uses when grading an
answer field. & \texttt{expected\_}\newline\texttt{responses} \\
Worked solution & Explanatory text describing how to solve a question. &
\texttt{generalfeedback\_}\newline\texttt{html} /
\texttt{generalfeedback\_}\newline\texttt{rendered}; generated:
\texttt{worked\_}\newline\texttt{solution\_html} \\
Grading contract & The answer-field definitions, evaluated question variables, teacher
answers, answer-test options, and PRT logic used to grade a response. &
Key-bearing fields in \texttt{source} and
\texttt{solving\_}\newline\texttt{with\_keys} \\
Full or partial credit & A PRT score of 1, or a score strictly between 0
and 1. & STACK score \\
Strict direct-equivalence form & Every answer field maps one-to-one to a PRT
with one terminal \texttt{AlgEquiv} node, default simplification, no test
options, and scores of 1 or 0. & Structural PRT feature \\
Round-trip check & Grading the teacher answer of an instance at its own
seed. & \texttt{roundtrip\_ok} \\
Invalid output & A format failure (no answer tags) or an extracted answer
that STACK does not accept as input. & Status in the study bundle \\
Concept label & One entry in the fixed 271-concept vocabulary, assigned when
the concept is required to solve a question. & \texttt{concept\_ids} \\
Thematic group & One of 22 broad groups that organize concept labels. &
Prefix of the concept ID \\
Expert-reference set & The 200 questions of the probability and
diagnostic samples. & \texttt{sample} \\
Model profile & A model together with its quantization, reasoning mode, and
decoding settings. & Experiment manifest \\
Dataset configuration & One loadable Parquet configuration: \texttt{source},
\texttt{annotations}, \texttt{expert\_reference},
\texttt{solving\_public}, or \texttt{solving\_with\_keys}. &
Hugging Face configuration name \\
\bottomrule
\end{tabular}
\captionof{table}{Controlled terminology and corresponding release names.
STACK, Maxima, CAS, and PRT are defined in the Introduction. Generated worked
solutions, splits, and attribution records are auxiliary Parquet tables.}
\label{tab:terms}
\par
\endgroup

\section{Evaluation Sets}
\label{app:frames}

Table~\ref{tab:frames} names the question sets and their uses.

\begin{table}[t!]
\centering
\footnotesize
\setlength{\tabcolsep}{2.5pt}
\begin{tabular}{@{}>{\raggedright\arraybackslash}p{0.27\columnwidth}
>{\raggedright\arraybackslash}p{0.16\columnwidth}
>{\raggedright\arraybackslash}p{0.49\columnwidth}@{}}
\toprule
Set & Size & Definition and use \\
\midrule
Corpus & 2{,}403 & All questions
(Section~\ref{sec:construction}). \\
STACK & 1{,}604 & All STACK questions; 1{,}603 are automatically gradable and
one free-text question requires manual assessment
(Sections~\ref{sec:construction} and~\ref{sec:validation}). \\
Labeling exclusion & 30 & Prespecified questions excluded only from the
labeling population; 3 occur in the randomized evaluation. \\
Labeling population & 1{,}574 & STACK questions after removing the preceding
30-question set; the population for design-weighted agreement
(Section~\ref{sec:annotation}). \\
Expert reference & 200 & A 140-question probability sample plus a separate
60-question diagnostic sample (Section~\ref{sec:annotation}). \\
Train / dev. & 1{,}802/318 & Questions remaining after removing the
expert reference and 83 near-duplicates of reference questions
(Section~\ref{sec:annotation}). \\
Randomized-evaluation exclusions & 75 & Union of two prespecified, disjoint
question sets; 5 questions also occur in the expert reference. \\
Randomized evaluation & 60 & Prespecified, category-capped seeded draw of
eligible questions
outside the expert reference and the
randomized-evaluation exclusions;
four instances per question (Section~\ref{sec:hero}). \\
Replicate comparison & 12 & First 12 randomized-evaluation questions in
draw order; the first two instances were each answered three times.
\\
Post-hoc pilot & 20 & Seeded draw, stratified by answer-test family, of
eligible single-field questions with a non-\texttt{AlgEquiv} test; disjoint
from the randomized evaluation; four instances per question
(Appendix~\ref{app:pilot}). \\
\bottomrule
\end{tabular}
\caption{Question sets, their sizes, and where they are used.}
\label{tab:frames}
\end{table}

\section{Information Boundaries}
\label{app:infoboundary}

Table~\ref{tab:infoboundary} states the information supplied in the two
model-facing procedures summarized in the main paper. Concept labeling uses
question text, visible answer options, and instructor-authored or generated
worked solutions, and produces concept IDs; it does not read raw
question-variable code, PRTs, or teacher-answer fields. Its inputs include
the 12 generated solutions that were produced with the teacher answer
(Section~\ref{sec:worked}).

\begin{table}[t!]
\centering
\footnotesize
\begin{tabular}{@{}>{\raggedright\arraybackslash}p{0.27\columnwidth}>{\raggedright\arraybackslash}p{0.64\columnwidth}@{}}
\toprule
Procedure & Information provided \\
\midrule
Concept labeling & Question text (STACK questions: fully evaluated seed-42
rendering; other question types: stored text), visible answer options, and a
worked solution when present (instructor-authored, or generated for 255 STACK
questions). \\
Worked-solution generation & Placeholder question structure, three
rendered instances, answer-field names and types, and
style examples; the PRT, evaluated Maxima variables, and (except for 12
questions) the teacher answer are withheld. \\
\bottomrule
\end{tabular}
\caption{Information supplied to the model-facing procedures. The code repository retains the model inputs and outputs for generated
solutions; its README lists the changes made for publication.}
\label{tab:infoboundary}
\end{table}

\section{Question-Type Distribution}
\label{app:types}

Table~\ref{tab:types} gives the distribution of question types.

\begin{table}[t!]
\centering
\centering
\footnotesize
\setlength{\tabcolsep}{3pt}
\begin{tabular}{lrr}
\toprule
Question type & $n$ & Auto-gradable \\
\midrule
STACK & 1{,}604 & 1{,}603 \\
Multichoice & 331 & 331 \\
Drag-and-drop into text & 218 & 218 \\
Essay & 94 & 0 \\
Description & 61 & 0 \\
True/false & 40 & 40 \\
Numerical & 34 & 34 \\
Cloze & 9 & 9 \\
Other five types & 12 & 12 \\
\midrule
Total & 2{,}403 & 2{,}247 \\
\bottomrule
\end{tabular}
\caption{Question types in the corpus. The single non-gradable STACK
question is explicitly flagged as free text. ``Other'' contains matching,
short-answer, select-missing-words, drag-and-drop onto image, and multiple
true/false.}
\label{tab:types}
\end{table}

\section{Known-Verdict Sanity Check}
\label{app:known-verdict}

The hand-constructed suite contains 39 pairs with a fixed verdict (29 equivalent
and 10 non-equivalent). Five
hard-equivalence forms are adapted from \mbox{ASyMOB} \citep{asymob2026}; the remaining pairs target
classic algebraic equivalences and selected matrix, unit, and piecewise failure
classes (Table~\ref{tab:known-verdict}).

\begin{table}[t!]
\centering
\centering
\scriptsize
\setlength{\tabcolsep}{2pt}
\begin{tabular}{lrrrr}
\toprule
Verifier & \begin{tabular}[b]{@{}c@{}}Equivalent\\accepted\end{tabular} &
\begin{tabular}[b]{@{}c@{}}Equivalent\\missed\end{tabular} &
\begin{tabular}[b]{@{}c@{}}False\\accepts\end{tabular} &
\begin{tabular}[b]{@{}c@{}}Not\\supported\end{tabular} \\
\midrule
STACK & 26 & 3 & 0/10 & 0 \\
SymPy \texttt{simplify} & 22 & 5 & 0/8 & 4 \\
Math-Verify 0.9.0 & 21 & 6 & 0/8 & 4 \\
\bottomrule
\end{tabular}
\caption{Known-verdict sanity check on 39 pairs. Accepted and missed partition each verifier's
supported equivalent pairs. False accepts are equivalence claims over supported
non-equivalent pairs. SymPy and Math-Verify do not evaluate four unit-bearing
pairs (two equivalent and two non-equivalent), whereas STACK evaluates
all 39. The three configurations produced no execution errors on
supported pairs. The suite is neither a population estimate nor a checker
ranking. Complete row-level outputs and converter settings are in the
\mbox{code repository}.}
\label{tab:known-verdict}
\end{table}

All three verifiers miss at least one piecewise identity involving
\texttt{max}, \texttt{min}, or \texttt{signum}; an auxiliary Z3 proof establishes
the three tested identities by showing that their negations are unsatisfiable
\citep{z3}.

\section{Detailed Randomized-Instance Results}
\label{app:variant-details}

Each profile contributes 240 instance responses and 48 additional same-prompt
responses, giving 288 responses per profile and \nheroresponses{} overall. For
the first 12 questions in draw order, the first two instances were
each answered three times.
Per question, same-prompt disagreement averages the three pairs for each of
those two prompts, while cross-instance disagreement averages all six pairs
among the four instances. Both rates distinguish full credit from
every other outcome, average questions equally, and are paired by question
rather than by response pair. The prespecified separation criterion requires
the paired 2{,}000-sample question-clustered bootstrap interval to exclude zero.
This comparison does not isolate an instance effect, which would require
repeated calls for every instance or a hierarchical design that separates
template, instance, and decoding variance.

\begin{table}[t!]
\centering
\centering
\footnotesize
\setlength{\tabcolsep}{3.5pt}
\begin{tabular}{lll}
\toprule
Model & Runtime & Reasoning / sampling \\
\midrule
GPT-5 (2025-08-07) & API & medium effort \\
Qwen3-32B & local Q4 & thinking, $T=0.6$ \\
Gemma 4-31B & local Q4 & thinking, $T=1.0$ \\
GLM-Z1-32B-0414 & local Q4 & thinking, $T=0.6$ \\
GLM-4-32B-0414 & local Q4 & standard, $T=0.6$ \\
\bottomrule
\end{tabular}
\caption{Evaluated model profiles. Model documentation is cited for
the local profiles \citep{qwen3,gemma4,glm4,glmz}; the table records the
study settings. GPT-5 supports configurable reasoning effort, fixed here at
medium \citep{gpt5}. Complete generation options are in the study bundle
(Appendix~\ref{app:reproducibility}).}
\label{tab:models}
\end{table}

\begin{table}[t!]
\centering
\centering
\scriptsize
\setlength{\tabcolsep}{2.8pt}
\begin{tabular}{@{}lrrr@{}}
\toprule
Profile & \shortstack{Full-credit rate\\\mbox{(\%) [95\% CI]}} &
\shortstack{Questions with\\0/1/2/3/4\\full-credit instances} &
\shortstack{Format failures\\(of 288)} \\
\midrule
GPT-5 & 95.0 [90.0, 98.8] & 1/1/1/3/54 & 0/288 \\
Qwen3-32B & 93.3 [87.5, 98.3] & 2/2/0/2/54 & 1/288 \\
Gemma 4-31B & 88.8 [81.2, 95.0] & 4/1/3/2/50 & 0/288 \\
GLM-Z1-32B & 78.8 [71.7, 85.4] & 3/0/12/15/30 & 31/288 \\
GLM-4-32B & 77.5 [69.2, 85.0] & 4/6/5/10/35 & 1/288 \\
\bottomrule
\end{tabular}
\caption{Complete per-profile summary when answers are graded exactly as
submitted. The full-credit-rate column uses 240 instances; the third column
counts the 60 questions by the number of instances receiving full credit.
Format failures use all 288 responses per profile.}
\label{tab:variant-details}
\end{table}

\begin{table}[t!]
\centering
\centering
\scriptsize
\setlength{\tabcolsep}{2.0pt}
\begin{tabular}{@{}lrrrr@{}}
\toprule
Profile & Mixed (all) & Mixed gradable & Invalid-only & Format-only \\
\midrule
GPT-5 & 5 & 1 & 4 & 0 \\
Qwen3-32B & 4 & 2 & 2 & 1 \\
Gemma 4-31B & 6 & 4 & 2 & 0 \\
GLM-Z1-32B & 27 & 5 & 22 & 19 \\
GLM-4-32B & 21 & 14 & 7 & 1 \\
\bottomrule
\end{tabular}
\caption{Post-hoc decomposition of mixed outcomes among the 60
questions. ``Mixed (all)'' means that one to three of four submitted responses
receive full credit. ``Mixed gradable'' contains both full- and non-full-credit
STACK-gradable responses. ``Invalid-only'' means that every STACK-gradable
response receives full credit and at least one other output is either a format
failure or STACK-ungradable; ``format-only'' is the subset caused solely by
format failures. The prespecified result remains primary.}
\label{tab:outcome-decomposition}
\end{table}

\begin{table}[t!]
\centering
\centering
\scriptsize
\setlength{\tabcolsep}{2.4pt}
\begin{tabular}{@{}lrrrr@{}}
\toprule
Profile & Same prompt & Cross instance & Difference & 95\% CI \\
\midrule
GPT-5 & 0.0 & 0.0 & 0.0 & [0.0, 0.0] \\
Qwen3-32B & 5.6 & 4.2 & $-$1.4 & [$-$4.2, 0.0] \\
Gemma 4-31B & 5.6 & 5.6 & 0.0 & [0.0, 0.0] \\
GLM-Z1-32B & 19.4 & 26.4 & $+$6.9 & [$-$9.7, 23.6] \\
GLM-4-32B & 13.9 & 16.7 & $+$2.8 & [$-$6.9, 13.9] \\
\bottomrule
\end{tabular}
\caption{Outcome disagreement (percentage points) on the 12-question
replicate subset. Same-prompt and cross-instance rates use six pairwise
comparisons per question. The difference is cross instance minus same prompt;
intervals use the paired question-clustered bootstrap. Every interval includes
zero. An interval is [0.0,~0.0] when every bootstrap resample yields a zero
paired difference.}
\label{tab:replicate-disagreement}
\end{table}

When each of the four instances is scored separately, the two GLM profiles
are ordered oppositely from their four-instance aggregate on one instance.
This is a descriptive single-instance observation rather than a leaderboard
claim.

Across all \nheroresponses{} responses, terminal outcomes are 1{,}254
full-credit, 112 gradable non-full-credit, 41 STACK-ungradable (status
\texttt{syntax\_invalid}), and 33 format-failure responses. The study bundle
(Appendix~\ref{app:reproducibility}) contains the complete response grid,
separated thinking channels, generation options, and checker verdicts.

\begin{table}[t!]
\centering
\centering
\scriptsize
\setlength{\tabcolsep}{2.2pt}
\begin{tabular}{@{}lrrrr@{}}
\toprule
Method & Verdicts & Agreement & False reject & False accept \\
\midrule
Normalized exact & \nherodecisive/\nherodecisive &
786/\nherodecisive{} (57.5\%) & \nstringdisagreements & 0 \\
SymPy & \nbridgecoverage/\nherodecisive &
\nsympyagreements/\nbridgecoverage{} (97.0\%) & 25 & 0 \\
Math-Verify & \nbridgecoverage/\nherodecisive &
\nmathverifyagreements/\nbridgecoverage{} (97.2\%) & 24 & 0 \\
\bottomrule
\end{tabular}
\caption{Diagnostic agreement with full- or zero-credit STACK
outcomes. Agreement is conditional on a verdict. Normalized exact matching
always returns a Boolean comparison. For each symbolic method, the
allowlisted conversion bridge reads \nbridgecoverage{} of the
\nherodecisive{} responses (61.9\%); the other 521
responses have no verdict because the bridge does not
support their syntax; this is not an incorrect verdict or a failure of the
underlying library.}
\label{tab:checker-diagnostics}
\end{table}

Table~\ref{tab:checker-diagnostics} reports the diagnostics. For covered
responses from contracts in strict direct-equivalence form, agreement is 99.8\%
for SymPy and 100.0\% for Math-Verify; both reach 94.0\% on richer contracts. All
24 Math-Verify disagreements and 24 of 25 SymPy disagreements occur on three
questions whose PRTs transform the submitted response before comparison.

\paragraph{Answer-extraction sensitivity (post hoc).}
The prespecified protocol reads the answer from the \texttt{<answer>} tags
and records a returned response without them as a format failure. GLM-Z1
accounts for 31 of the 33 format failures in the 1{,}440 responses. Without
new model calls, we recovered answers from these 31
outputs under three fixed rules of increasing tolerance and graded them with
STACK (Table~\ref{tab:extraction-sensitivity}). \emph{Closing tag} accepts an
output that begins with the bare word \texttt{answer} and ends with the
closing tag; \emph{answer marker} accepts any output that begins with
\texttt{answer}; \emph{single expression} additionally accepts an output that
consists of one line. STACK awards full credit to 30 of the 31 recovered
answers and zero to one; recovered answers are graded, not assumed correct. The
prespecified result remains primary: it describes the complete profile,
including compliance with the requested format, whereas the tolerant rows
describe the content of the answers. Under every rule the
cross-instance-minus-same-prompt interval for GLM-Z1 still includes zero. The
other four profiles have at most one format failure each and were not
regraded, so the table does not support ranking profiles under a tolerant
rule.

A separate regrade that removes outer braces from extracted answers
changes nine response scores from zero to full credit (five for GLM-Z1 and
four for GLM-4; five of the nine are replicate responses). On the four
instances, full credit then becomes 192 of 240 for GLM-Z1 and 187 of 240 for
GLM-4. This regrade is not combined with the rules above.

\begin{table}[t!]
\centering
\scriptsize
\setlength{\tabcolsep}{2.2pt}
\begin{tabular}{@{}lrrrr@{}}
\toprule
Extraction rule & Recovered &
\shortstack{Full credit\\of 240 (\%)} &
\shortstack{Questions with\\0/1/2/3/4\\full-credit\\instances} &
\shortstack{Format\\failures\\(of 288)} \\
\midrule
Prespecified & 0 & 189 (78.8) & 3/0/12/15/30 & 31 \\
Closing tag & 11 & 199 (82.9) & 3/0/6/17/34 & 20 \\
Answer marker & 30 & 215 (89.6) & 3/0/4/5/48 & 1 \\
Single expression & 31 & 216 (90.0) & 3/0/4/4/49 & 0 \\
\bottomrule
\end{tabular}
\caption{Post-hoc answer-extraction sensitivity for GLM-Z1. ``Recovered''
counts the format failures, of 31, from which the rule extracts an answer;
each recovered answer was graded by STACK at its original seed. The first row
is the prespecified result reported in Table~\ref{tab:variant-details}.}
\label{tab:extraction-sensitivity}
\end{table}

\section{Generated Worked Solutions}
\label{app:gf}

The release contains \nreleasedgeneratedgf{} generated worked solutions. For
each row, metadata records whether it was approved by a mathematics professor
or released under machine-only criteria. Of the 252 released worked
solutions, 111 are expert-approved and 141 meet the machine-only criteria. Machine-only release requires full STACK
credit for the structured final answer, clean presentation, a displayed result
matching the teacher answer, and no automated derivation warning.

These criteria support release and downstream review; they do not establish
that every explanatory step is logically complete or pedagogically optimal.
Users seeking step-level reasoning supervision should restrict to rows with
\texttt{release\_\allowbreak tier} equal to
\texttt{expert\_\allowbreak approved}; the 141 machine-only rows are marked
\texttt{machine\_\allowbreak checked\_\allowbreak not\_\allowbreak expert\_\allowbreak reviewed}.
The code repository preserves the model inputs and outputs of solution
generation, with the changes made for publication listed in its README; the released table records the row-level evidence fields and
whether a solution was supplied as labeling context.

\section{Concept-Labeling Baseline Details}
\label{app:tagging}

\paragraph{Policy compatibility.}
The archived corpus-scale prompt contains 19 short label definitions; the
released vocabulary contains 20, including clarified scopes for LA.11 and
LA.20. A 200-question sensitivity run using those two released scopes gives
\nsilverdefsensfone\% design-weighted micro-F1 on the probability sample, a
paired difference of $+0.6$ points (95\% CI
$[-1.1, 2.3]$). Four probability-sample questions differ between the archived
evaluation labels and the released expert reference; excluding them gives
\nsilversensitivityfone\% rather than \nsilverfone\%.

\begin{table}[t!]
\centering
\centering
\scriptsize
\setlength{\tabcolsep}{3pt}
\begin{tabular}{lrrrr}
\toprule
Training positives & Concepts & TF--IDF F1 & GBERT F1 & Modern-1B F1 \\
\midrule
0 & \nsupportzero{} & 0.0 & 0.0 & 0.0 \\
1--4 & \nsupportonefour{} & \ntfidfonefour{} & \ngbertonefour{} &
\nmodernonefour{} \\
5--19 & \nsupportfivenineteen{} & \ntfidffivenineteen{} &
\ngbertfivenineteen{} & \nmodernfivenineteen{} \\
20+ & \nsupporttwentyplus{} & \ntfidftwentyplus{} &
\ngberttwentyplus{} & \nmoderntwentyplus{} \\
\bottomrule
\end{tabular}
\caption{Long-tail diagnostic on the 140-question probability sample.
Concepts are grouped by their number of positive model-generated training
examples;
entries are unweighted micro-F1 percentages computed within each concept
bucket. The zero-support bucket provides no positive training examples to
any supervised system. Modern-1B is ModernGBERT-1B.}
\label{tab:support}
\end{table}

The prevalence baseline assigns every question the per-concept training prevalence.
The TF--IDF system concatenates word uni/bi-grams and character-within-word
3--5-grams, then fits 271 class-balanced one-vs-rest logistic regressions.
$C\in\{0.5,1,2\}$ is selected on the development set ($C=2$).

GBERT uses a 271-dimensional sigmoid head and weighted binary cross-entropy;
positive-class weights are clipped to $[1,20]$. We fine-tune with AdamW
($2\times10^{-5}$ learning rate, 0.01 weight decay), batch size 16, and maximum
length 384. Early stopping on model-generated development labels (patience 10)
selected the checkpoint at epoch 105; 11.0\% of training inputs exceed the
length limit. Training took 2{,}463 seconds on an NVIDIA RTX 6000 Ada Generation with PyTorch
2.13.0 and Transformers 4.57.3. Global thresholds selected on the
development split are .05, .54, and .67 for prevalence, TF--IDF, and GBERT.

ModernGBERT-1B uses the same data, classification head,
loss, learning rate, maximum length, batch size, seed, and early-stopping rule
as GBERT. The checkpoint selected at epoch 14 reaches
\nmodernfone{}\% F1 (95\% CI [\nmoderncilow{}, \nmoderncihigh{}]) and uses a
global threshold of .46. Training took 1{,}769
seconds on the same GPU using bfloat16 autocast.

\paragraph{Near-duplicate grouping.}
These groups control the data split; they are not author-provided lineages. We
normalize names by lowercasing them and removing parenthetical text, numbers,
punctuation, and standalone Roman numerals I--VIII or letters a--e, then join
questions whose normalized names match. For learner-visible text, we lowercase,
collapse whitespace, and retain the first 4{,}000 characters. Exact matches are
joined. For approximate matching, we retain lowercase letters, digits, and
German letters and represent each text as the set of its consecutive
three-character strings. We join a pair when its Jaccard overlap, defined as the
number of shared strings divided by the number of distinct strings in either
text, is at least .90. The corpus-wide approximate pass compares questions only
within buckets that share the first 120 normalized characters and contain
2--40 questions. An additional unblocked pass tests each non-reference question
against the expert-reference set and joins it to the first match at or above
.90. Matches are combined transitively: if A matches B and B matches C, all
three enter one group. A final exhaustive comparison found no training or
development text at or above .90 similarity to an expert-reference text. The
140-question probability sample contains 139 groups under this procedure;
trained-baseline intervals keep the single two-question group together, whereas
the Sonnet reference analysis resamples questions within source-bank-category
strata.

\section{Post-Hoc Contract Pilot}
\label{app:pilot}

The study in Section~\ref{sec:hero} contains only \texttt{AlgEquiv} answer
tests. We ran a small pilot on questions whose PRTs
use other tests. It is post hoc, and its protocol and question draw were
fixed before the first model call.
It
illustrates grading mechanisms on selected questions. It is not a prevalence
estimate or a model ranking, and it does not cover questions with several
answer fields.

\paragraph{Selection.}
Candidates met the question criteria of Section~\ref{sec:hero} with these changes: at
least one PRT node uses a test that is neither \texttt{AlgEquiv} nor
\texttt{Diff}, the packaged instance passes the round-trip check, and the 60
study questions are
excluded. To make a comparison with symbolic checkers
possible, a question was eligible only if the conversion bridge of
Section~\ref{sec:hero} reads the teacher answers of all four instances.
Checker coverage in the pilot is therefore conditional on this
rule and says nothing about coverage on richer contracts in general. A seeded
draw stratified by answer-test family selected 20 questions: eight
with
form-sensitive tests (\texttt{EqualComAss}, \texttt{SingleFrac},
\texttt{FacForm}), five with the integration test \texttt{Int}, four with
numerical-tolerance tests, and three with \texttt{SubstEquiv}. Eleven of the
20 PRTs also contain \texttt{AlgEquiv} nodes. Structural features overlap: 12
PRTs branch, 10 use test options, five test a derived response expression, and
two assign an explicit partial score.

The five profiles, the prompt, the
extraction rule, and the grading path are those of Section~\ref{sec:hero},
with four instances per question and no replicates, which gives 400
responses. One deviation: the Qwen3 model tag served a newer build than in the
original study, so Qwen3 results are not comparable between the two.

\paragraph{Outcomes.}
Table~\ref{tab:pilot-outcomes} accounts for all 400 responses.

\begin{table}[t!]
\centering
\scriptsize
\setlength{\tabcolsep}{3pt}
\begin{tabular}{@{}lrrrrrr@{}}
\toprule
Profile & Full & Zero & \shortstack{Partial\\(0.5)} &
\shortstack{Format\\failure} & \shortstack{STACK-\\ungradable} & Total \\
\midrule
GPT-5 & 61 & 11 & 8 & 0 & 0 & 80 \\
Qwen3-32B & 49 & 19 & 8 & 0 & 4 & 80 \\
Gemma 4-31B & 56 & 16 & 8 & 0 & 0 & 80 \\
GLM-Z1-32B & 45 & 9 & 5 & 15 & 6 & 80 \\
GLM-4-32B & 49 & 23 & 7 & 0 & 1 & 80 \\
\midrule
Total & 260 & 78 & 36 & 15 & 11 & 400 \\
\bottomrule
\end{tabular}
\caption{Outcomes of the post-hoc pilot: 20 questions, four instances, five
profiles. Scores are those of the authored contracts. The table is not a
model ranking.}
\label{tab:pilot-outcomes}
\end{table}

\paragraph{Partial credit.}
All 36 partial scores equal 0.5, occur in all five profiles, and come from the
two integration questions whose PRT assigns a partial score. In both, a first
node applies \texttt{Int} to the response; if it fails, a second node
compares the derivative of the response with the integrand and awards 0.5
when they are equal, with feedback that asks for the constant of integration. In all 36
cases the response omitted the constant. Exact matching and both symbolic
checkers, which compare with the single key, reject all 36.

\paragraph{Comparison with generic checks.}
For the 338 responses with full or zero credit,
Table~\ref{tab:pilot-checkers} compares the three secondary diagnostics with
the STACK verdict. Normalized exact matching rejects 139 of the 260
full-credit responses. The symbolic checkers return a verdict for 326
responses. SymPy rejects 22 full-credit responses and Math-Verify 16. Sixteen
in each case are answers to one question that asks for the imaginary unit to
be written \texttt{j}, which our conversion bridge reads as a free variable;
this is a limitation of the bridge, not an effect of the authored contract.
The other six SymPy rejections do reflect the contract: five answers lie
within a numerical tolerance that an exact comparison ignores, and one names
the constant of integration differently.

\begin{table}[t!]
\centering
\scriptsize
\setlength{\tabcolsep}{3pt}
\begin{tabular}{@{}lrrrr@{}}
\toprule
Method & Verdicts & Agree & \shortstack{Rejects\\full credit} &
\shortstack{Accepts\\zero credit} \\
\midrule
Normalized exact & 338 & 199 & 139 & 0 \\
SymPy & 326 & 295 & 22 & 9 \\
Math-Verify & 326 & 301 & 16 & 9 \\
\bottomrule
\end{tabular}
\caption{Secondary diagnostics against the STACK verdict on the 338 pilot
responses with full or zero credit. Symbolic-checker coverage is conditional
on the selection rule.}
\label{tab:pilot-checkers}
\end{table}

\paragraph{Zero scores that both checkers accept.}
Both checkers accept the same nine responses that STACK scores zero, in three
groups of three. (i)~An exponent left as a product, such as \texttt{4*2} for
the teacher answer \texttt{8}, in a question that asks for the exponent $x$
in $(c^a)^b=c^x$. The first node tests equality up to commutativity and
associativity (\texttt{EqualComAss}), which does not evaluate the product, and
no later node awards credit. (ii)~A sum of fractions left uncomputed, in a
question that asks to compute and reduce (trace~B). (iii)~A correct
complex root written differently from the stored expression (trace~C). The
second author judged the six zero scores in (i) and (ii) intended and the
three in (iii) unintended: these answers are correct and
deserve full credit. An authored contract can thus also misgrade, and a STACK
verdict is the verdict of that contract, not independent ground truth.
Contracts are also not uniformly demanding: a numerical-tolerance question that
asks for a rounded decimal gave full credit to unevaluated sums with the right
value.

\paragraph{Invalid output.}
\mbox{GLM-Z1} produced all 15 format failures: 14 lack the answer tags, and
one stopped at the token limit before writing them. Of the 11 STACK-ungradable responses, six contain a
multiplication sign that the answer field of one question forbids, a
restriction the prompt did not state; two call a function with the wrong
number of arguments; one omits a multiplication sign; and two answers
wrapped in \texttt{float} were rejected at validation for a reason we could
not determine, although the same answers without the wrapper earn full
credit. These last two may reflect our pipeline rather than the model.

\paragraph{Grading traces.}
Each path below is read from the stored PRT and the recorded score and was
confirmed by replaying the response in STACK. Feedback is
translated from German.

{\raggedright
\emph{Trace A: partial credit.} Task (seed 9201):
$\int (e^{2x}-e^{-2x})\,e^{5x}\,dx$. Teacher answer:
\texttt{\%e\string^(7*x)/7-\allowbreak\%e\string^(3*x)/3+c}. GPT-5:
\texttt{exp(7*x)/7-\allowbreak exp(3*x)/3}. The PRT first sets
\texttt{f:~diff(ans1,v)}, the derivative of the response with respect to the
integration variable \texttt{v} (here $x$). Node~0, \texttt{Int(ans1, ta)}: true gives score 1
and stops; false leads to node~1. Node~1, \texttt{AlgEquiv(f, p)}, where
\texttt{p} is the integrand: true adds 0.5 with the feedback ``Do not forget
the constant of integration!'' Path: node~0 false, node~1 true; score 0.5.
Exact matching, SymPy, and Math-Verify reject the response.

\emph{Trace B: intended zero for a required form.} Task (seed 9201): compute
$\tfrac{4}{5}+\tfrac{8}{6}$ and reduce. Teacher answer: \texttt{32/15}.
GLM-4: \texttt{(4/5)+(8/6)}. Node~0, \texttt{EqualComAss(ans, ta)}: true
gives 1; false leads to node~2. Node~2, \texttt{AlgEquiv(ans, ta)}: true gives
0 with the feedback ``You still need to combine and reduce the fractions.''
Path: node~0 false, node~2 true; score 0. Exact matching rejects the
response; SymPy and Math-Verify accept it.

\emph{Trace C: unintended zero.} Task (seed 9202): give a non-real root of a
cubic equation in the form $x+iy$. Teacher answer:
\texttt{(3*\%i)/2+\allowbreak 3\string^(3/2)/2}. Qwen3:
\texttt{3*sqrt(3)/2 + 3*\%i/2}, the same number. Nodes~0 and~1,
\texttt{EqualComAss} against the two non-real roots: true gives 1. Nodes~2
and~3, \texttt{AlgEquiv} of the expanded response against the same roots:
true gives 0 with the feedback ``Your answer should be in the form $x+iy$.''
Path: nodes~0 and~1 false, node~2 true; score 0, although the response has
that form. The credit-bearing nodes accept only rearrangements of the stored
expression, and at this seed Maxima stores $3\sqrt{3}/2$ as
\texttt{3\string^(3/2)/2}; the same value entered as
\texttt{3\string^(3/2)/2+\allowbreak(3*\%i)/2} earns full credit. Exact
matching rejects the response; SymPy and Math-Verify accept it.
\par}

\section{Thematic Groups}
\label{app:groups}

Table~\ref{tab:groups} lists the \ncodes{} thematic groups of the concept
vocabulary. A concept label names mathematical knowledge or a method
(Section~\ref{sec:annotation}); its group is the prefix of its ID (GRDL in
GRDL.04), and the groups are the top-level keys of the released vocabulary
file. Reducing a
label set to its groups is therefore a deterministic string operation, not a
further model prediction. The German names are the group headings under which
the vocabulary was shown to the labeling model; the English names are our
translations. The counts are numbers of vocabulary labels, not of assignments.

\setlength{\intextsep}{6pt plus 2pt minus 2pt}
\begin{table}[!ht]
\centering
\scriptsize
\setlength{\tabcolsep}{2.5pt}
\begin{tabular}{@{}l>{\raggedright\arraybackslash}p{0.38\columnwidth}>{\raggedright\arraybackslash}p{0.31\columnwidth}r@{}}
\toprule
Prefix & German name & English name & Labels \\
\midrule
LOG & Logik & Logic & 8 \\
SET & Mengenlehre & Set theory & 5 \\
GRDL & Grundlagen & Fundamentals & 21 \\
FKN & Funktionen & Functions & 34 \\
C & Komplexe Zahlen & Complex numbers & 8 \\
VEC & Vektoren & Vectors & 13 \\
GEO & Geometrie & Geometry & 6 \\
LA & Lineare Algebra & Linear algebra & 20 \\
SEQ-LIM & Folgen und Grenzwerte & Sequences and limits & 6 \\
DR & Differentialrechnung & Differential calculus & 13 \\
SER & Zahlenreihen & Series & 3 \\
INT & Integralrechnung & Integral calculus & 12 \\
ODE & Gew{\"o}hnliche Differential\-gleichungen & Ordinary differential equations & 12 \\
PR & Potenzreihen & Power series & 7 \\
FR & Fourierreihen & Fourier series & 4 \\
FT & Fouriertransformation & Fourier transform & 5 \\
LT & Laplace-Transformation & Laplace transform & 5 \\
PROB & Wahrscheinlichkeits\-rechnung & Probability & 20 \\
STAT & Statistik & Statistics & 13 \\
FINA & Finanzmathematik & Financial mathematics & 9 \\
MULTI & Mehrdimensionale Analysis & Multivariable calculus & 17 \\
NUM & Numerik & Numerical methods & 30 \\
\midrule
Total & & & \nconcepts{} \\
\bottomrule
\end{tabular}
\caption{The \ncodes{} thematic groups of the concept vocabulary.}
\label{tab:groups}
\end{table}

\section{Reproducibility Artifacts}
\label{app:reproducibility}

The code repository includes corpus builders, validation tests, labeling prompts,
near-duplicate-separated split manifests, saved baseline probabilities, the
five-seed render audit, the known-verdict suite, and the randomized-instance
evaluation protocol. The study bundle in that repository contains the sampled
questions, prompts,
raw model outputs, grading records, analysis code, and bootstrap outputs. It
also preserves 170 responses at seeds retained in source-course exports and
their prespecified secondary analysis. Because the source-course seed-selection
process is undocumented, these rows are archived but excluded from manuscript
aggregates.
For rights clearance after the baseline runs, one non-STACK training
question was independently rewritten, and question text was reworded where
rights required it. The release substitutes the new wording, retains the
outputs obtained on the earlier wording, and lists each replacement in a
manifest.
The software package submitted with the reviewed version of this paper
contained per-response files
of the randomized-instance study from the outer-brace regrade of
Appendix~\ref{app:variant-details}, not from the primary run (nine
scores and the checker outputs of three other responses differ).
The repository ships
the primary results, keeps the regrade as
a sensitivity analysis, and
documents the correction; no number in this paper is affected.
The dataset release contains the vocabulary and the labeling policy, and the
code repository contains the prompt of the corpus-scale labeling run.
The dataset ships with Croissant metadata
\citep{croissant} and a datasheet \citep{gebru2021}.

Media are released only where rights are cleared; replacements and omissions
are recorded in the release manifests, and omitted media can reduce the
usability of affected questions. In the labeling input, 80 question
texts contain images (101 images, 51 of them with alternative text) and five
questions use images as answer options; text-only use of these questions is
limited, and the model study excluded questions with images. For the 88
questions with a selection input (a dropdown, radio, checkbox, or Boolean
answer field), the
public instances mark where a choice is made but do not list the choices,
which the question templates define.
The release credits TH K{\"o}ln pool questions to the pool's authors, questions
taken or adapted from another source to that source, and other questions to
their source-bank institution; \texttt{AUTHORS.md} names the known contributors. Worked solutions
retain any author recorded in the source.
An institutional host name and local file-path prefixes in
question content were replaced by neutral placeholders.

\section{Use of AI}
\label{app:ai}

We used Claude Sonnet 4.6 to generate concept labels across the corpus
(Section~\ref{sec:annotation}) and candidate worked solutions
(Section~\ref{sec:worked}). The release marks both kinds of content as
model-generated and records the review status of the released worked
solutions. We also used AI
assistants to improve the clarity, grammar, and style of the author-written
text, for proofreading and LaTeX formatting, and for coding and code review;
the authors reviewed and tested all changes.

\end{document}